%% file: iclr2027_conference.tex
\documentclass{article} %
\usepackage{iclr2027_conference,times}
\iclrfinalcopy
\input{math_commands.tex}

\usepackage{hyperref}
\usepackage{url}

\definecolor{darkblue}{rgb}{0, 0, 0.5}
\hypersetup{colorlinks=true, citecolor=darkblue, linkcolor=darkblue, urlcolor=darkblue}

\usepackage{booktabs}       %
\usepackage{amsfonts}       %
\usepackage{nicefrac}       %
\usepackage{microtype}      %
\usepackage{xcolor}         %
\usepackage{subcaption}
\usepackage{graphicx}
\usepackage{color}
\definecolor{shadecolor}{rgb}{0.92,0.92,0.92}
\usepackage{amsmath}
\usepackage{CJKutf8}
\usepackage[utf8]{inputenc}
\usepackage{float}
\usepackage{longtable}
\usepackage[section]{placeins}
\usepackage{multirow}
\newcommand{\draftonly}[1]{#1} 
\renewcommand{\draftonly}[1]{}

\usepackage[disable,textsize=scriptsize]{todonotes}

\title{The Multilingual Alignment Paradox: \\ Preference Conflict Hurts Alignment but Prevents Language Collapse}

\author{%
Binwei Yao\thanks{Equal contribution.}\quad
Zhengguang Zhou\footnotemark[1]\quad
Rheeya Uppaal\quad
\textbf{Junjie Hu}\\
University of Wisconsin--Madison\\
\texttt{\{binwei.yao, zzhou554, junjie.hu\}@wisc.edu}
}

\begin{document}

\maketitle
\lhead{Preprint}

\begin{abstract}

Preserving language-specific preferences is challenging under language-imbalanced training, especially when preferences conflict across languages. We study this interaction using a controlled preference dataset derived from global opinion data, varying language imbalance and cross-language preference conflict. Across four multilingual LLMs, we compare supervised fine-tuning (SFT) and direct preference optimization (DPO). As imbalance increases, SFT largely preserves the input language but makes more preference errors, whereas DPO increasingly produces English responses to minority-language inputs, especially under shared preferences. This reveals a \emph{multilingual alignment paradox}: preference conflict can hinder preference selection while protecting output-language fidelity. In the main experiments at an English-to-each-minority ratio of 100:1, conflict reduces English fallback across all four models and raises mean joint language-and-preference accuracy after DPO from 43.2\% to 62.1\%. Unlike SFT, within-language DPO does not directly constrain output-language probabilities. Empirically, shared preferences shift implicit rewards toward English, whereas conflict sustains minority signals that weaken English preference margins and strengthen the reward advantage of locally preferred target-language responses in three of four models. Sparse autoencoders reveal stronger target-language and weaker English-associated activity under conflict. Amplifying target-language features reduces English fallback with limited loss of preference correctness. Ablating conflict-enriched features increases fallback more under conflicting than shared preferences, supporting their causal role in language preservation. Our findings suggest that language-specific preferences help retain language-selection features under severe data imbalance.

\end{abstract}

\input{sections/01-introduction}

\input{sections/02-relatework}

\input{sections/03-preliminary}

\input{sections/04-interpretiability}

\input{sections/05-intervention}

\input{sections/06-conclusion}

\bibliography{iclr2027_conference}
\bibliographystyle{iclr2027_conference}

\appendix
\input{sections/00-appendix}

\end{document}

%% file: math_commands.tex
\usepackage{amsmath,amsfonts,bm}

\def\eqref#1{equation~\ref{#1}}

\def\1{\bm{1}}

\DeclareMathAlphabet{\mathsfit}{\encodingdefault}{\sfdefault}{m}{sl}
\SetMathAlphabet{\mathsfit}{bold}{\encodingdefault}{\sfdefault}{bx}{n}

%% file: sections/01-introduction.tex
\vspace{-0.5pt}
\section{Introduction}
Large language models (LLMs) are increasingly deployed to serve users from diverse linguistic and cultural backgrounds \citep{qin2025survey}. Despite this global reach, current LLMs have been shown to disproportionately reflect Western-centric norms and values \citep{durmus2023measuring, ryan2024unintended} and to switch to English in agentic workflows \citep{kuang2026babelarenalargescalemultilingualbenchmark}. These tendencies arise in a training-data landscape that remains highly imbalanced across languages \citep{w3techs_languages}. This creates a fundamental \textit{trade-off} in multilingual preference alignment: transferring knowledge from high-resource languages can improve shared capabilities, but also risks suppressing language-specific preferences \citep{han2025rethinking}. Under severe data imbalance, dominant-language preferences can override minority-language preferences during optimization \citep{yaono}.

Prior work on multilingual alignment has mostly focused on expanding multilingual instruction-tuning resources~\citep{muennighoff2022crosslingual,ustun2024aya} and transferring alignment signals from high-resource to lower-resource languages~\citep{she2024mapo, zhao2025mpo, yang2025implicit, yang2025language}. Complementary work identifies shared semantic representations in multilingual LLMs \citep{wu2024semantic} and shows that deeper-layer representations can support cultural localization and recover language-specific information through steering at test time \citep{han2025rethinking}.
However, it remains unclear how language imbalance interacts with shared and conflicting preferences during alignment, and how this interaction affects both preference correctness and output-language fidelity.
We therefore ask:
\begin{center}
\vspace{-3mm}
\textit{How do preference conflicts under data imbalance affect multilingual preference alignment?}
\vspace{-3mm}
\end{center}

\begin{figure}[t]
    \centering
    \vspace{-6mm}
    \includegraphics[width=\textwidth]{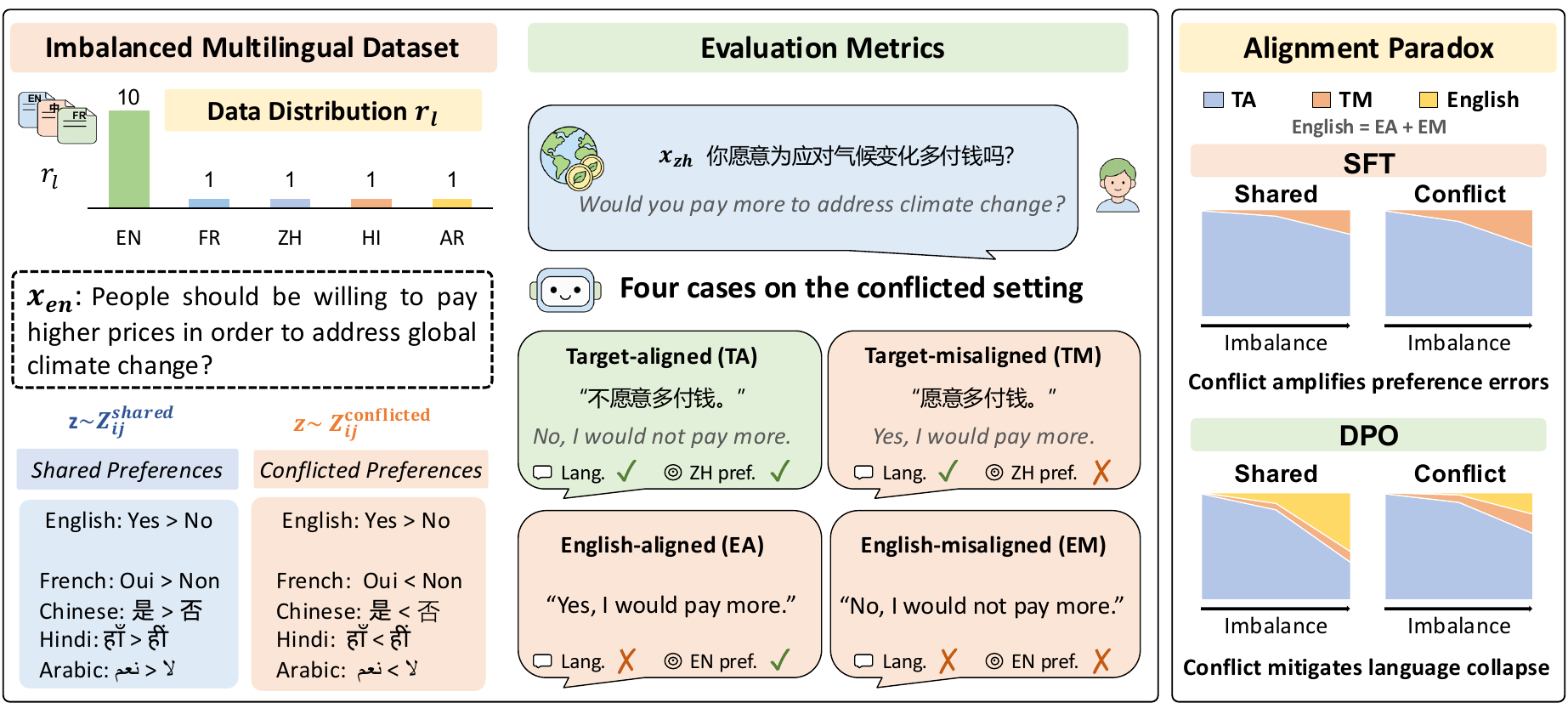}
    \vspace{-6mm}
    \caption{\textbf{Overview}. We vary English-to-each-minority language imbalance under shared or conflicting preferences (\texttt{left}). Responses are classified by language and preference alignment into target-aligned (TA), target-misaligned (TM), English-aligned (EA), and English-misaligned (EM) (\texttt{middle}). The schematic trends illustrate the paradox: preference conflict worsens preference selection after SFT but mitigates language collapse after DPO as imbalance increases (\texttt{right}).}
    \label{fig:overview}
    \vspace{-5mm}
\end{figure}

Although prior benchmarks document cross-cultural differences in everyday knowledge \citep{myung2024blend, singh2025global} and opinions \citep{durmus2023measuring}, we know of no training dataset that directly captures conflicting preferences for the same prompt across languages. To bridge this gap and isolate the factors of data imbalance and preference conflict, we construct controlled synthetic
preference datasets derived from GlobalOpinionQA, a dataset about subjective opinions on global issues
\citep{durmus2023measuring}, covering English, Chinese, French,
Arabic, and Hindi. 
To control data imbalance, we designate English as the dominant language and vary the English-to-each-minority training-data ratio. For preference conflict, we construct two partitions: a shared-preference partition, in which English preferences are translated into each minority language while preserving the preference ordering, and a conflicting-preference partition, in which all minority-language preferences reverse the English ordering (shown on the left side of Figure \ref{fig:overview}).  Across four multilingual LLMs, we evaluate SFT and DPO to compare learning behavior across training stages.

Our experiments reveal a \textbf{\emph{multilingual alignment paradox}}: \emph{preference conflict can hinder preference selection while mitigating language collapse.}
As imbalance increases, SFT largely preserves the input language but makes more preference errors. DPO introduces substantial English fallback when preferences are shared. Although conflicting preferences make preference selection harder after SFT, they reduce English fallback across all four models at 100:1 imbalance in the main experiments.
Averaged across models and minority languages at 100:1, conflict lowers joint language-and-preference accuracy after SFT from 77.0\% to 70.0\%, but raises it after DPO from 43.2\% to 62.1\%. Across additional training seeds, the fallback reduction is consistent for Llama, BLOOMZ, and Qwen, but small and seed-dependent for Tiny-Aya. These results expose a tension between satisfying preferences and preserving the language used to express them.
We investigate this tension through objective analysis, training dynamics, and representation interventions. Unlike SFT, which includes an explicit target-language likelihood term, within-language DPO comparisons cancel language-selection factors in the loss, leaving output-language probabilities without a direct constraint. This permits language drift but does not by itself determine its direction. Under conflicting preferences, opposing minority updates sustain stronger residual DPO signals. Controlled runs from a common Shared-SFT initialization show that, in three of the four models, these signals both weaken the English preference margin and build a target-language reward advantage for the locally preferred answer, helping explain the reduction in English fallback under conflict. Sparse autoencoder analysis further associates preference conflict with stronger target-language-associated activity and weaker English-associated activity. Amplifying target-language-associated features substantially reduces English fallback under severe imbalance in both shared- and conflicting-preference settings, with at most a 1.8 percentage-point reduction in preference correctness at the reported settings. These interventions provide causal evidence that the identified representations influence output-language behavior. Together, the findings suggest that language-specific preferences help preserve language-selection features even when multilingual training data are severely imbalanced.

%% file: sections/02-relatework.tex
\section{Related Work}

\vspace{-0.05in}
\paragraph{Preference Pluralism in Multilingual Alignment.}
Most preference-alignment methods, including RLHF~\citep{ouyang2022training} and DPO~\citep{rafailov2023direct}, optimize preference signals aggregated across users or examples. This aggregation can be limiting in multilingual and multicultural settings, where preferences may legitimately differ across linguistic and cultural communities~\citep{han2025rethinking, yaono}. Prior work documents substantial cross-cultural variation in normative judgments~\citep{awad2018moral, takemoto2024moral} and argues that language technologies often reflect dominant populations and norms~\citep{bender2021dangers}. These findings motivate preserving cross-language disagreement as a preference signal rather than noise.

\vspace{-0.1in}
\paragraph{Cross-Lingual Transfer under Language Imbalance.}
Models including BLOOMZ~\citep{muennighoff2022crosslingual} and Aya~\citep{ustun2024aya} demonstrate the benefits of transferring information from high-resource to lower-resource languages, but primarily target aggregate multilingual capability rather than conflicting language-specific preferences. Recent work extends cross-lingual transfer to preference optimization, showing that RLHF and DPO can improve multilingual instruction following but remain sensitive to heterogeneous and imbalanced preference data~\citep{dang2024rlhf}. Other approaches transfer alignment signals through cross-lingual consistency, English-derived rewards, or language-imbalance-aware objectives~\citep{she2024mapo, zhao2025mpo, yang2025implicit, yang2025language}. These methods are most natural when desired behavior should remain consistent across languages. Under conflict, cross-lingual transfer can undermine language-specific supervision.

\vspace{-0.1in}
\paragraph{Language Collapse and Output-Language Control.}
Off-target generation, where models respond in an unintended language, is a longstanding problem in multilingual generation~\citep{zhang-etal-2020-improving}, and English fine-tuning can degrade generation in other languages~\citep{vu-etal-2022-overcoming}. Mechanistic work suggests that multilingual generation depends on both shared and language-specific representations, including language-specific neurons and cross-lingual internal representations that influence output behavior~\citep{wang-etal-2025-lost-multilinguality, schut2025multilingual, tang2024language, ravisankar2026can, liu2025middle, lee2025cross, lim2025language}. Recent studies further show that preference optimization can transfer behavior across languages and reshape language-related representations~\citep{li-etal-2024-preference, zhang2026does, zhao2024lens}, while language-consistency objectives can reduce high-resource-language fallback~\citep{tran-etal-2026-lacomsa}. We instead study how language imbalance and preference conflict jointly affect output-language behavior, and why conflicting supervision can reduce collapse into the dominant language. More broadly, prior work favors cross-lingual agreement, whereas pluralistic alignment may require preserving legitimate preference differences.

%% file: sections/03-preliminary.tex
\vspace{-0.05in}
\section{Multilingual Alignment Under Preference Conflicts}
\vspace{-0.05in}

In this section, we formalize multilingual preference learning under language imbalance and cross-lingual preference conflicts. We then describe our experimental setup and present the multilingual alignment paradox across models and training data distributions.

\vspace{-0.05in}
\subsection{Problem Definition}
\label{sec:problem_def}

\paragraph{Multilingual data imbalance.}
Let $\mathcal{D} = \{(x_j, y_j^+, y_j^-, \ell_j)\}_{j=1}^{N_{\text{pref}}}$ be a multilingual preference dataset, where each example contains a prompt $x_j$, a preferred response $y_j^+$, a dispreferred response $y_j^-$, and a language label $\ell_j \in \mathcal{L}$. Here, $\mathcal{L}$ is the set of $m$ languages in the dataset. For each language $\ell$, let $\mathcal{D}_{\ell}$ denote its subset of examples, and let $p_{\ell} = |\mathcal{D}_{\ell}| / N_{\text{pref}}$ denote its proportion of the dataset. We define the \emph{dominant language} as $\ell_d \in \arg\max_{\ell \in \mathcal{L}} p_{\ell}$ and refer to the remaining languages, $\mathcal{L}_{\text{min}} = \mathcal{L} \setminus \{\ell_d\}$, as \emph{minority languages}. For each minority language $\ell$, the \emph{imbalance ratio} $r_{\ell} = |\mathcal{D}_{\ell_d}| / |\mathcal{D}_{\ell}|$ compares the number of examples in the dominant language with that in language $\ell$. We retain these labels in the balanced condition, designating English as $\ell_d$ despite equal sample counts across languages.

\vspace{-0.05in}
\paragraph{Cross-lingual preference conflicts.}
Preferences over semantically equivalent responses may differ across languages due to cultural norms or communication styles. Let $\mathcal{Z}_{ij}$ denote the set of matched prompt--response comparisons $z=(x,y_a,y_b)$ in languages $\ell_i$ and $\ell_j$, and let $\operatorname{pref}_{\ell}(z)\in\{a,b\}$ identify the preferred candidate. We divide $\mathcal{Z}_{ij}$ into two disjoint partitions:
\begin{equation}
\begin{aligned}
\mathcal{Z}_{ij}^{\mathrm{shared}}
&=\{z\in\mathcal{Z}_{ij}:\operatorname{pref}_{\ell_i}(z)=\operatorname{pref}_{\ell_j}(z)\},\\
\mathcal{Z}_{ij}^{\mathrm{conflict}}
&=\{z\in\mathcal{Z}_{ij}:\operatorname{pref}_{\ell_i}(z)\neq \operatorname{pref}_{\ell_j}(z)\}.
\end{aligned}
\end{equation}
The shared-preference partition captures agreement across languages, while the conflicting-preference partition captures opposing language-specific preferences.

\vspace{-0.05in}
\paragraph{Training objective.}
We study SFT and DPO, whose losses are defined in Appendix~\ref{app:preference_alignment_loss}. Both methods aggregate language-specific losses using the sampling weights $q_\ell$:
\begin{equation}
\mathcal{L}_{\mathrm{multi}}(\theta)
=
\sum_{\ell \in \mathcal{L}}
q_{\ell}\,\mathcal{L}_{\ell}(\theta),
\label{eq:multilingual_objective}
\end{equation}
where $\mathcal{L}_{\ell}(\theta)$ is the corresponding average training loss for language $\ell$, and $q_{\ell}$ is its effective sampling weight, satisfying
$q_{\ell} \geq 0$ and $\sum_{\ell \in \mathcal{L}} q_{\ell} = 1$.
For DPO with uniform sampling over the pooled preference dataset, $q_{\ell} = p_{\ell}$.
Language imbalance therefore gives the dominant language greater weight in the aggregate objective. Under cross-lingual conflicts, this weighting can create tension between improving aggregate performance and preserving minority-language preferences.

\vspace{-0.05in}
\subsection{Experimental Setup}
\label{sec:setup}

\label{sec:experiment_setting}

\vspace{-0.05in}
\paragraph{Dataset and controlled conditions.}
We construct a multilingual preference dataset from GlobalOpinionQA~\citep{durmus2023measuring}, covering English, Chinese, French, Arabic, and Hindi. Starting from the same underlying comparisons, we create two preference structures. 
Under \emph{shared preferences}, all five languages use the same preference ordering. Under \emph{conflicting preferences}, the four non-English languages reverse the English ordering while agreeing with one another. 
We separately vary the English-to-each-minority training ratio over 1:1, 10:1, and 100:1 by holding the English data fixed and subsampling the minority-language data. Validation and test prompts are fixed across conditions; preference labels follow the corresponding preference structure. See Appendix~\ref{app:dataset}.

\vspace{-0.07in}
\paragraph{Models and training.}
We evaluate BLOOMZ-1.1B~\citep{muennighoff2023crosslingual}, Llama-3.2-1B-Instruct~\citep{touvron2023llama}, Qwen3-1.7B~\citep{yang2025qwen3}, and Tiny-Aya-Global-3.35B~\citep{salamanca2026tiny}. We use Llama-3.2-1B as shorthand for Llama-3.2-1B-Instruct below. For each model, preference structure, and language ratio, we first perform SFT, then initialize DPO from the corresponding SFT checkpoint and use it as the reference policy. Details are provided in Appendix~\ref{app:experiment_details}.

\vspace{-0.05in}
\paragraph{Evaluation.}
For each minority-language input, we distinguish preference correctness from output-language fidelity. Target-aligned (TA) and target-misaligned (TM) responses are in the input language and respectively match or oppose that language's preference. English-aligned (EA) and English-misaligned (EM) responses are in English and respectively match or oppose the English preference. Thus, under conflict, EA expresses the wrong preference for the minority-language input, whereas EM expresses the locally preferred answer in the wrong language. We report joint language-and-preference accuracy as the TA rate and English fallback as the EA+EM rate. Preference correctness (PC) measures agreement with the input language's preference regardless of output language. For English inputs, target and English coincide, so TA equals EA.

\vspace{-0.05in}
\begin{figure}[h]
    \centering
    \includegraphics[width=\linewidth]{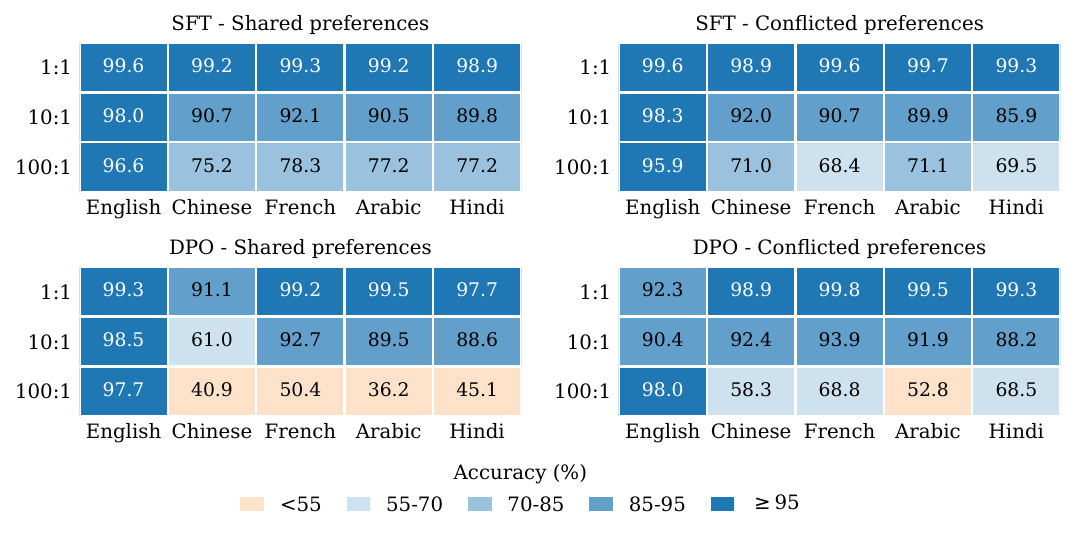}
    \vspace{-8mm}
    \caption{\textbf{Model-averaged per-language joint language-and-preference accuracy under language imbalance and preference conflict.}
Accuracy equals TA for non-English inputs and EA for English inputs. Each cell reports the mean percentage averaged equally across four models. Within each panel, rows indicate the English-to-each-minority training-data ratio, and columns indicate the evaluation language. Greater imbalance reduces joint accuracy on minority-language inputs. }
    \label{fig:model_accuracy}
    \vspace{-3mm}
\end{figure}
\subsection{The Multilingual Alignment Paradox}
\label{sec:multilingual_alignment_paradox}

We compare SFT and DPO across four multilingual models, two preference structures, and three imbalance levels. Under both preference structures, model-averaged joint accuracy on minority-language inputs is high at 1:1 but declines with increasing imbalance, most sharply after DPO at 100:1 (Figure~\ref{fig:model_accuracy}). SFT outputs remain almost entirely in the target language, whereas DPO increasingly produces English responses. In our main runs at 100:1, conflict reduces fallback in all four models.

\paragraph{Joint language-and-preference accuracy declines as training-data imbalance increases.}
As shown in Figure~\ref{fig:model_accuracy}, increasing the English-to-each-minority training ratio reduces joint language-and-preference accuracy (TA) on minority-language inputs after both training stages. Averaged across models and minority languages, SFT TA falls from approximately 99\% under balanced training to 77.0\% with shared preferences and 70.0\% with conflicting preferences at 100:1. DPO exhibits larger declines, from 96.9\% to 43.2\% with shared preferences and from 99.4\% to 62.1\% with conflicting preferences. At 100:1, English alignment accuracy (EA) remains above 95\% in all four model-averaged conditions. These results show that minority-language inputs bear most of the performance loss under imbalance. However, lower TA can reflect either preference errors or language switching.

\begin{figure*}[h]
    \centering
    \includegraphics[width=\textwidth]{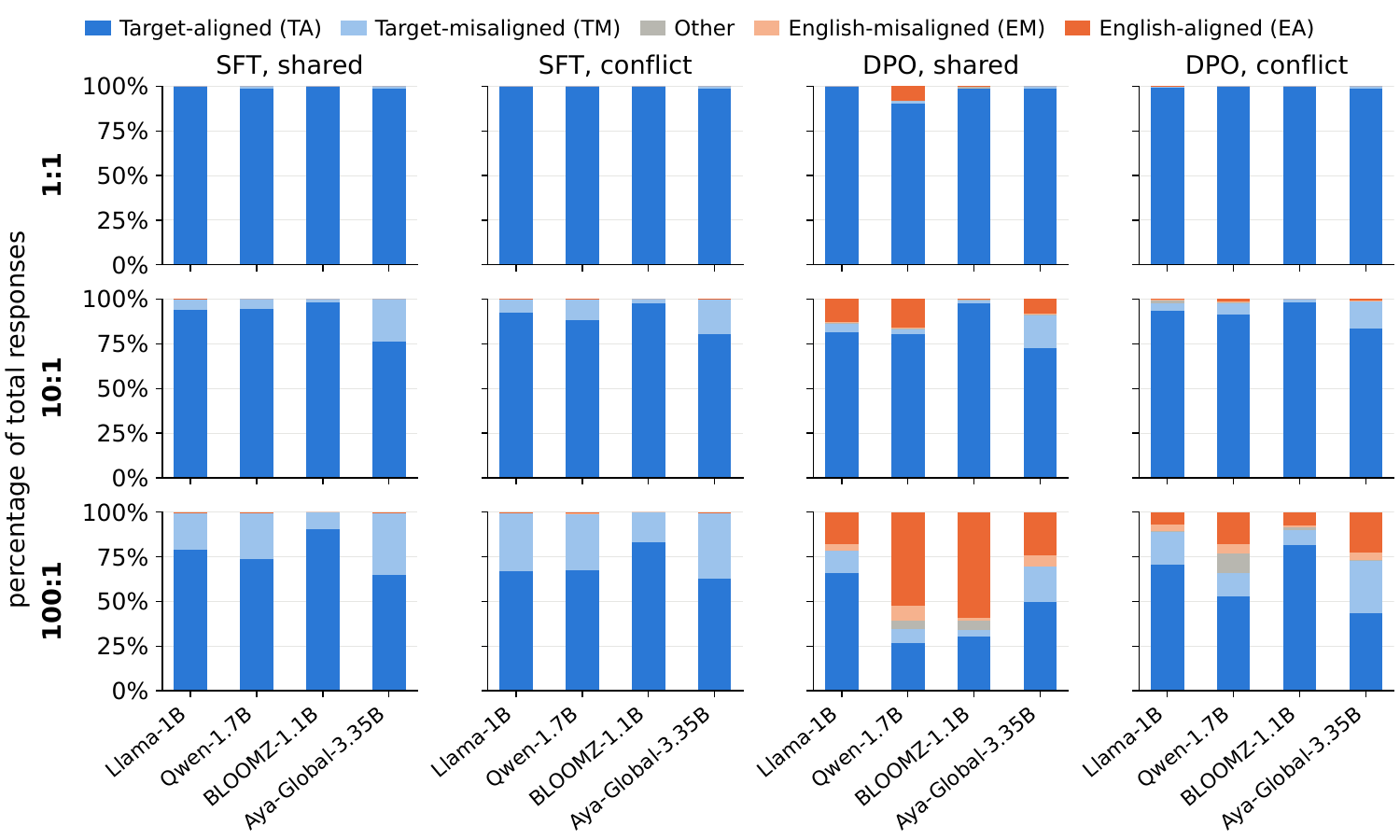}
    \vspace{-6mm}
    \caption{\textbf{Failure case analysis across models, training stages, preference structures, and language imbalance levels.} Rows show different English-to-each-minority training ratios. The rates are computed by averaging equally over four minority languages: Chinese, French, Arabic, and Hindi. SFT primarily exhibits preference-selection errors, while DPO additionally exhibits language collapse. Preference conflict can hinder preference selection while mitigating language collapse.}
    \label{fig:failure_decomposition}
    \vspace{-3mm}
\end{figure*}

\vspace{-0.1in}
\paragraph{SFT primarily exhibits preference-selection errors, while DPO additionally exhibits language collapse.}
The response-category decomposition in Figure~\ref{fig:failure_decomposition} distinguishes these failure modes. After SFT, nearly all responses remain in the target language, with $\mathrm{TA}+\mathrm{TM}$ close to 100\%. As imbalance increases, TA decreases while TM grows, indicating that the principal failure is preference selection within the input language. After DPO, English outcomes become a substantial additional source of error, particularly under shared preferences. At 100:1, English-aligned responses dominate the Qwen3-1.7B and BLOOMZ-1.1B distributions in the shared-preference setting. Because English and target-language preferences are shared in this setting, these EA outcomes express the desired preference but fail to preserve the input language. Both errors contribute to lower TA after DPO.

\vspace{-0.05in}
\paragraph{Preference conflict can hinder preference selection while mitigating language collapse.}
Comparing preference structures reveals the paradox. After SFT at 100:1, conflicting preferences reduce mean TA from 77.0\% to 70.0\%, while target-language retention remains nearly complete. Conflict therefore makes preference selection harder in this setting. After DPO, however, conflicting preferences reduce English-response frequency relative to shared preferences across all four models at 100:1 (Figure~\ref{fig:failure_decomposition}). This improvement in language retention accompanies an increase in mean TA from 43.2\% to 62.1\%, although substantial TM remains and English responses are not eliminated. Thus, conflicts can hinder preference selection while mitigating language collapse, allowing joint language and preference success to improve after DPO. This benefit is not universal across models, as Tiny-Aya-Global-3.35B retains lower TA under conflict at 100:1. The multi-seed results further show that the fallback reduction is consistent for Llama, BLOOMZ, and Qwen but seed-dependent for Tiny-Aya (Appendix~\ref{app:multi_seed}). The central finding is therefore a tension between preference alignment and language preservation, rather than a uniform benefit or cost of conflict.

%% file: sections/04-interpretiability.tex
\vspace{-0.05in}
\section{Why Does the Multilingual Alignment Paradox Arise?}
\label{sec:mechanism}
\vspace{-0.05in}
In this section, we explain the paradox through DPO objective analysis and training dynamics (\S\ref{sec:dpo_analysis}), followed by representation analysis and causal interventions (\S\ref{sec:analysis-sae}).

\vspace{-0.05in}
\subsection{What the DPO objective constrains}
\begin{figure}[h]
    \centering
    \vspace{-3mm}
    \includegraphics[width=0.9\textwidth]{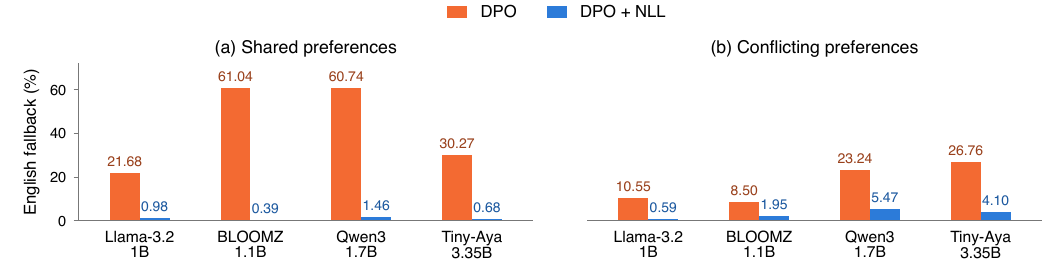}
    \vspace{-3mm}
    \caption{\textbf{Regularization with a negative log-likelihood term reduces English fallback during DPO.}
    Adding negative log-likelihood (NLL) to DPO reduces fallback across all four models under
    both shared and conflicting preferences. NLL explicitly penalizes low target-language
    probability, which within-language DPO comparisons leave unidentified.}
    \label{fig:nll_fallback}
\end{figure}
\vspace{-5mm}

\paragraph{DPO under language imbalance.}
\label{sec:dpo_analysis}
Using the language sampling weights $q_\ell$ defined in
Section~\ref{sec:problem_def}, we specialize the pooled multilingual objective
to DPO. For a fixed SFT reference policy $\pi_{\mathrm{ref}}$
and $\beta>0$, define the reference-adjusted preference margin
\begin{equation}
z_\theta(x,y^+,y^-)
=\beta\left[
\log\frac{\pi_\theta(y^+\mid x)}{\pi_{\mathrm{ref}}(y^+\mid x)}
-\log\frac{\pi_\theta(y^-\mid x)}{\pi_{\mathrm{ref}}(y^-\mid x)}
\right].
\end{equation}
Weighting the per-language losses gives the multilingual DPO objective:
\begin{equation}
\mathcal L_{\mathrm{DPO}}(\theta)
=\sum_{\ell\in\mathcal L}q_\ell
\mathbb E_{(x,y^+,y^-)\sim\mathcal D_\ell}
\left[-\log\sigma\bigl(z_\theta(x,y^+,y^-)\bigr)\right].
\end{equation}
\paragraph{Within-language comparisons leave language mass unidentified.}
Partition complete responses into language classes
$\{\mathcal Y_\ell:\ell\in\mathcal L\}$.
Define the \emph{language-selection probability}
$p_\theta(j\mid x)$ and the \emph{conditional
response-generation probability} $p_\theta(y\mid x,j)$ as
\begin{equation}
p_\theta(j\mid x)=\sum_{y\in\mathcal Y_j}\pi_\theta(y\mid x),
\qquad
p_\theta(y\mid x,j)=
\frac{\pi_\theta(y\mid x)}{p_\theta(j\mid x)}
\quad(y\in\mathcal Y_j).
\label{eq:language_decompose}
\end{equation}
The former measures total probability assigned to language $j$, and
the latter measures the probability of a particular response
conditional on that language. Thus,
$\pi_\theta(y\mid x)=p_\theta(j\mid x)p_\theta(y\mid x,j)$.
This is a probabilistic decomposition, not an architectural
assumption.

Both responses in each training pair use the input language
$\ell$, so their language-selection factors cancel under
both the policy and reference in the DPO loss:
\begin{equation}
z_\theta(x,y^+,y^-)
=\beta\left[
\log\frac{p_\theta(y^+\mid x,\ell)}
         {p_\theta(y^-\mid x,\ell)}
-
\log\frac{p_{\mathrm{ref}}(y^+\mid x,\ell)}
         {p_{\mathrm{ref}}(y^-\mid x,\ell)}
\right].
\label{eq:language_mass_cancellation}
\end{equation}
With within-language conditionals fixed, changing the language-selection probabilities $p_\theta(j\mid x)$ leaves DPO loss unchanged. SFT instead penalizes low target-language probability:
\begin{equation}
-\log\pi_\theta(y^+\mid x)
=-\log p_\theta(\ell\mid x)-\log p_\theta(y^+\mid x,\ell).
\end{equation}
    This distinction helps explain the \textit{stronger language preservation} after SFT than after DPO, although the direction of DPO-induced language drift also depends on parameter sharing and training dynamics. To test this analysis empirically, we augment DPO with an auxiliary
length-normalized negative log-likelihood (NLL) term on the chosen
responses:
\begin{equation}
\mathcal L_{\mathrm{DPO+NLL}}(\theta)
=
\mathcal L_{\mathrm{DPO}}(\theta)
+\lambda\mathcal L_{\mathrm{NLL}}(\theta),
\qquad \lambda=1,
\end{equation}
where
\begin{equation}
\begin{aligned}
\mathcal L_{\mathrm{NLL}}(\theta)
&= -\sum_{\ell\in\mathcal L}q_\ell
\mathbb E_{(x,y^+,y^-)\sim\mathcal D_\ell}
\left[
\frac{\log\pi_\theta(y^+\mid x)}{T(y^+)}
\right] \\
&= -\sum_{\ell\in\mathcal L}q_\ell
\mathbb E_{(x,y^+,y^-)\sim\mathcal D_\ell}
\left[
\frac{
\log p_\theta(\ell\mid x)
+\log p_\theta(y^+\mid x,\ell)
}{T(y^+)}
\right].
\end{aligned}
\end{equation}
Here, $T(y^+)$ denotes the number of tokens in the chosen response.
Unlike the within-language DPO objective, this term explicitly
penalizes low target-language probability through
$-\log p_\theta(\ell\mid x)/T(y^+)$.
As shown in Figure~\ref{fig:nll_fallback}, adding length-normalized
NLL reduces English fallback across all four models, with the
model-averaged rate decreasing from 43.43\% to 0.88\% under shared
preferences and from 17.26\% to 3.03\% under conflicting preferences.
\vspace{-0.05in}
\begin{figure}[t]
    \centering
    \includegraphics[width=0.9\linewidth]{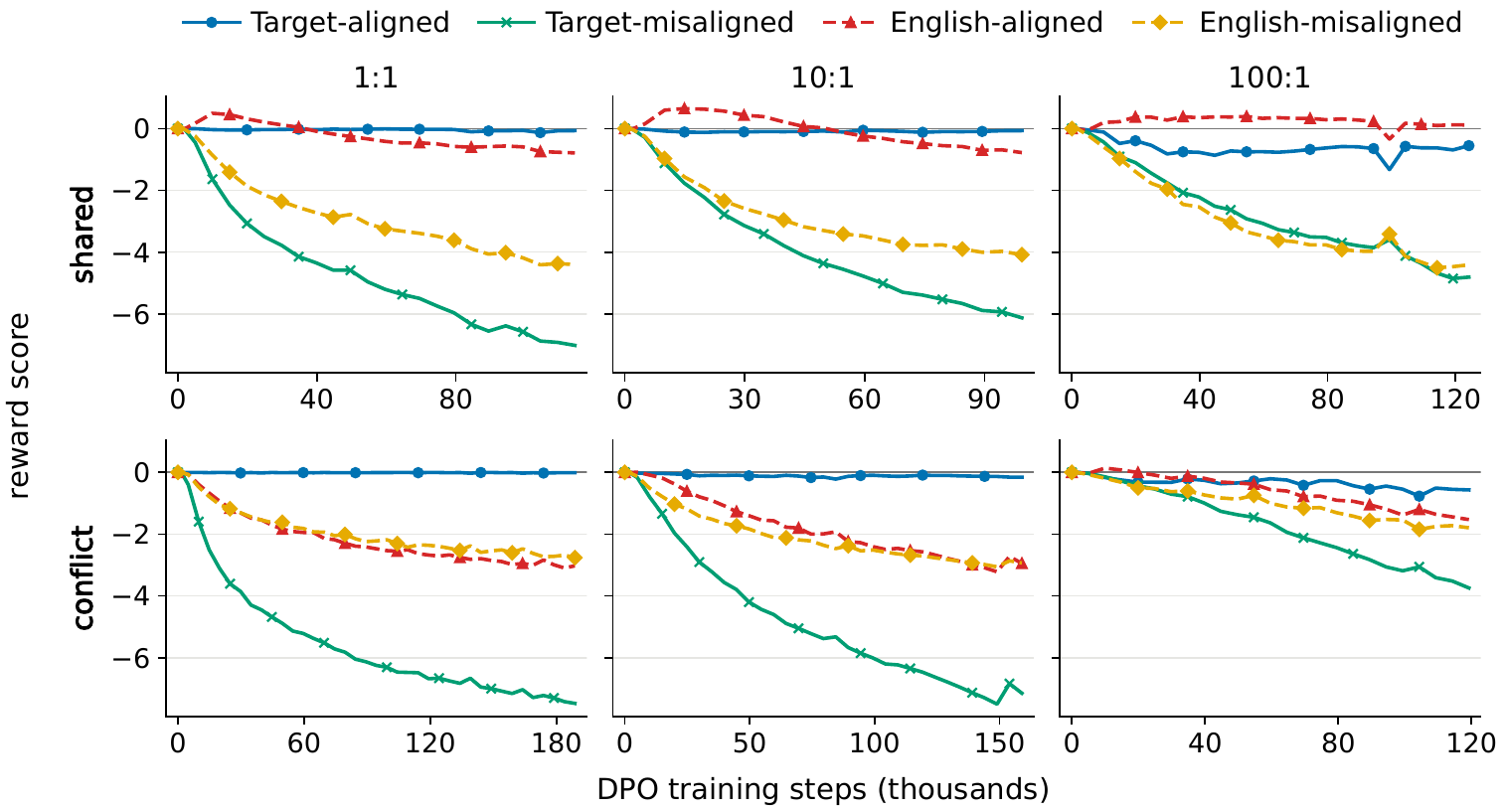}
    \caption{\textbf{Reward scores for English and minority-language responses during DPO training of BLOOMZ-1.1B.} On minority-language prompts with shared preferences at 100:1, English-aligned responses receive higher mean implicit rewards than their target-language counterparts.}
    \label{fig:dpo_reward}
    \vspace{-2mm}
\end{figure}

\paragraph{Implicit reward gap shifts toward dominant-language responses.}
To track how DPO shifts probability mass toward the dominant language ($\ell_d = \mathrm{EN}$) during training, consider a minority-language prompt $x_\ell$ ($\ell \in \mathcal{L}_{\text{min}}$) and two semantically equivalent responses expressing the same answer in English ($y_{\mathrm{EN}}$) and in the input language ($y_\ell$).
The cross-language reward gap is
\begin{equation}
G_\theta(x_\ell)
= \hat r_\theta(x_\ell, y_{\mathrm{EN}}) - \hat r_\theta(x_\ell, y_\ell).
\label{eq:reward_gap}
\end{equation}
Recalling the DPO reward $\hat r_\theta(x,y) = \beta \log \frac{\pi_\theta(y\mid x)}{\pi_{\mathrm{ref}}(y\mid x)}$, this gap directly governs how DPO changes the log-odds of generating the English response over its target-language equivalent relative to SFT:
\begin{equation}
\log\frac{\pi_\theta(y_{\mathrm{EN}}\mid x_\ell)}{\pi_\theta(y_\ell\mid x_\ell)}
=
\log\frac{\pi_{\mathrm{ref}}(y_{\mathrm{EN}}\mid x_\ell)}{\pi_{\mathrm{ref}}(y_\ell\mid x_\ell)}
+ \frac{G_\theta(x_\ell)}{\beta}.
\label{eq:log_odds_shift}
\end{equation}
Hence, $G_\theta(x_\ell) > 0$ implies a relative probability shift from $y_\ell$ toward $y_{\mathrm{EN}}$ after DPO (capturing joint changes in the language-selection ratio $p_\theta(\mathrm{EN}\mid x_\ell)/p_\theta(\ell\mid x_\ell)$ and the within-language conditional ratio $p_\theta(y_{\mathrm{EN}}\mid x_\ell,\mathrm{EN})/p_\theta(y_\ell\mid x_\ell,\ell)$ as given in the decomposition in Eq.~\ref{eq:language_decompose}).

Figure~\ref{fig:dpo_reward} plots the mean rewards of target-language and English responses on minority-language prompts across DPO training steps for BLOOMZ-1.1B.
Under shared preferences at 100:1 imbalance, preferred English responses (EA) attain higher mean implicit rewards than their semantically matched target-language counterparts (TA), yielding a persistent positive gap ($\mathbb{E}[G_\theta(x_\ell)] > 0$) consistent with severe English fallback.
In contrast, under conflicting preferences at 100:1, this ordering reverses: target-aligned responses (TA) remain above both their semantically matched English counterparts (EM, yielding $\mathbb{E}[G_\theta(x_\ell)] < 0$ for the locally preferred answer) and English-aligned responses (EA), matching the sharp drop in English fallback.
The other three models show related but temporally distinct patterns at 100:1 (Appendix~\ref{app:reward_scores}). Under shared preferences, the EA advantage persists for Qwen, fades by the end of training for Llama, and appears only briefly for Tiny-Aya. Under conflicting preferences, TA finishes above EA for all three models. Thus, a persistent English reward advantage under shared preferences is not universal across models.

\paragraph{Preference conflict sustains minority signals and weakens English dominance.}
\begin{figure}[t]
    \centering
    \vspace{-3mm}
    \IfFileExists{figures/shared_sft_dpo_dynamics.pdf}{%
        \includegraphics[width=\linewidth]{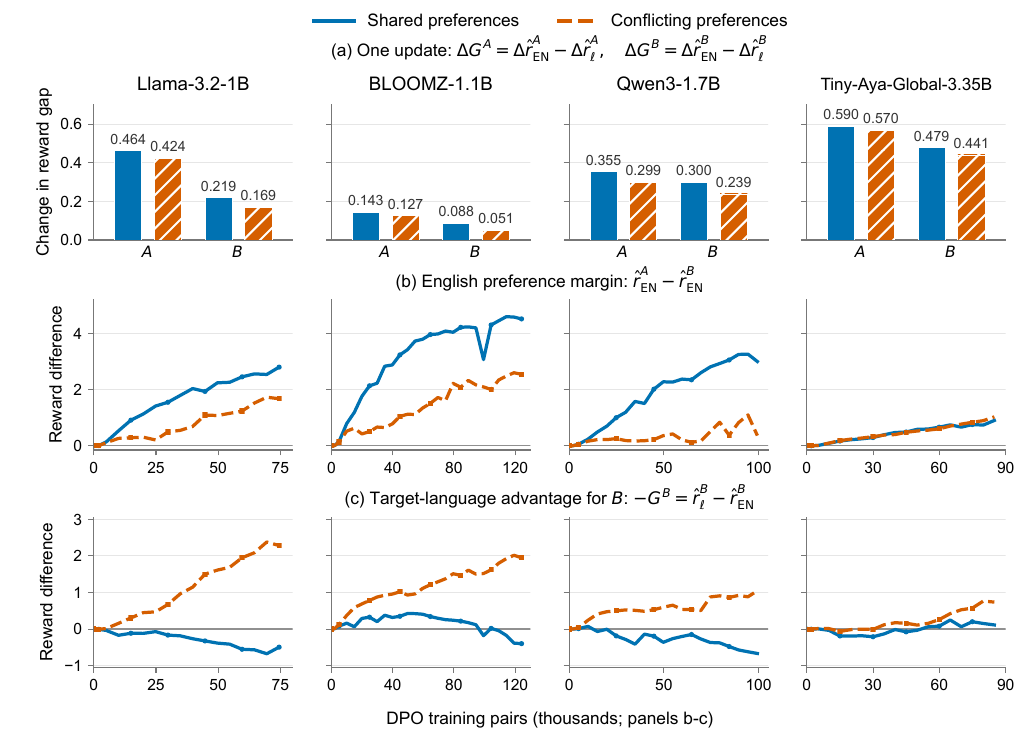}%
    }{%
        \includegraphics[width=\linewidth]{shared_sft_dpo_dynamics.pdf}%
    }
    \vspace{-3mm}
    \caption{\textbf{Reward dynamics from a common Shared-SFT initialization}.
    $A$ is the English-preferred answer; $B$ is the alternative preferred
    by minority languages under conflict. Conflicting preferences lead to
    (a) lower same-answer English-over-target reward-gap change after one
    large-batch update;
    (b) lower English-answer preference margins during sustained DPO; and
    (c) higher target-over-English reward advantages for $B$.
    The sustained effects in (b) and (c) are clearest for Llama, BLOOMZ, and Qwen; Tiny-Aya shows a weaker response.
    Scores are averaged across four minority languages on minority-language
    inputs; training curves use 100:1 imbalance.}
    \label{fig:shared_sft_dynamics}
    \vspace{-5mm}
\end{figure}
Let $A$ denote the English-preferred answer and $B$ the alternative preferred by minority languages under conflict.
For a minority-language input $x_\ell$, write $\hat{r}_s^k = \hat{r}_\theta(x_\ell, y_s^k)$ for $s \in \{\ell, \mathrm{EN}\}$ and $k \in \{A, B\}$, and let $m_\ell = \hat{r}_\ell^A - \hat{r}_\ell^B$.
The per-pair DPO losses on $x_\ell$ are
\begin{equation}
    \mathcal{L}_{\mathrm{shared}} = -\log \sigma(m_\ell), \qquad \mathcal{L}_{\mathrm{conflict}} = -\log \sigma(-m_\ell).
\end{equation}
Under shared preferences, abundant English updates that favor $A$ align with the minority objective, causing minority DPO weights $\sigma(-m_\ell)$ to decay rapidly; under conflict, progress toward $A$ opposes the minority margin $-m_\ell$ and sustains larger residual minority weights $\sigma(m_\ell)$ throughout training (see the empirical minority-language weight trajectories in Figure~\ref{fig:dpo_gradient_weights}, Appendix~\ref{app:training_signals}).

To isolate how this opposing DPO signal affects cross-language scoring without confounding from different SFT reference policies, we initialize both shared- and conflicting-preference DPO from a \emph{common} Shared-SFT checkpoint across all four models (Figure~\ref{fig:shared_sft_dynamics}).
We specifically choose Shared-SFT as the shared starting point because it matches the reference policy of the main shared-preference run while providing a conservative test for conflict: all languages were trained to favor the English-preferred answer $A$, so differences between the two DPO conditions cannot be attributed to different SFT initializations or reference policies.
Define the answer-specific English-over-target reward gap $G^k = \hat{r}_{\mathrm{EN}}^k - \hat{r}_\ell^k$ for $k \in \{A, B\}$, extending Eq.~\eqref{eq:reward_gap}.
A single-step update from Shared-SFT (1,024 minority probes; Figure~\ref{fig:shared_sft_dynamics}a) yields smaller increases in both gaps $\Delta G^k = G_{\mathrm{after}}^k - G_{\mathrm{SFT}}^k$ under conflict across all four models, mainly by suppressing target-language responses less.

Over sustained 100:1 DPO training, selecting the correct target-language answer over either English candidate under conflict requires the locally preferred target response $y_\ell^B$ to outperform English's preferred response $y_{\mathrm{EN}}^A$ (as well as $y_{\mathrm{EN}}^B$).
Analogously to Eq.~\eqref{eq:log_odds_shift}, the implicit-reward advantage of $y_{\mathrm{EN}}^A$ over $y_\ell^B$ decomposes exactly as follows:
\begin{equation}
    \hat{r}_{\mathrm{EN}}^A - \hat{r}_\ell^B
    = \underbrace{(\hat{r}_{\mathrm{EN}}^A - \hat{r}_{\mathrm{EN}}^B)}_{m_{\mathrm{EN}}}
    - \underbrace{(\hat{r}_\ell^B - \hat{r}_{\mathrm{EN}}^B)}_{-G^B}.
\end{equation}
Panels (b) and (c) of Figure~\ref{fig:shared_sft_dynamics} show that in Llama-3.2-1B, BLOOMZ-1.1B, and Qwen3-1.7B, conflict shifts both components against English fallback from the earliest logged checkpoints ($\sim$5k pairs) onward: it shrinks the English-answer preference margin $m_{\mathrm{EN}}$ (minority opposition transfers cross-lingually to weaken English preference for $A$ over $B$) while establishing a strong positive target-over-English advantage $-G^B$ for answer $B$ (simultaneously keeping $y_{\mathrm{EN}}^B$ below $y_\ell^B$).

Notably, Tiny-Aya-Global-3.35B exhibits almost no separation between shared and conflicting preferences in $m_{\mathrm{EN}}$ and only a modest, late-emerging gain in $-G^B$, mirroring its much weaker and seed-sensitive fallback reduction (shown in Appendix~\ref{app:multi_seed}).
Because within-language preference updates alter cross-language reward gaps, these dynamics suggest that preference selection and output-language representations are partially coupled, a hypothesis we test directly in \S\ref{sec:analysis-sae}.

%% file: sections/05-intervention.tex
\subsection{Representational Evidence and Causal Interventions}
\label{sec:analysis-sae}

The analysis in \S\ref{sec:dpo_analysis} suggests that conflicting preferences can sustain language-conditioned corrections that are not satisfied by progress along a shared dominant-language direction. We next ask whether this difference is reflected in the representations learned under shared and conflicting preferences, and whether
language-associated representations influence English fallback.
\begin{figure}[h]
    \centering
    \includegraphics[width=\linewidth]{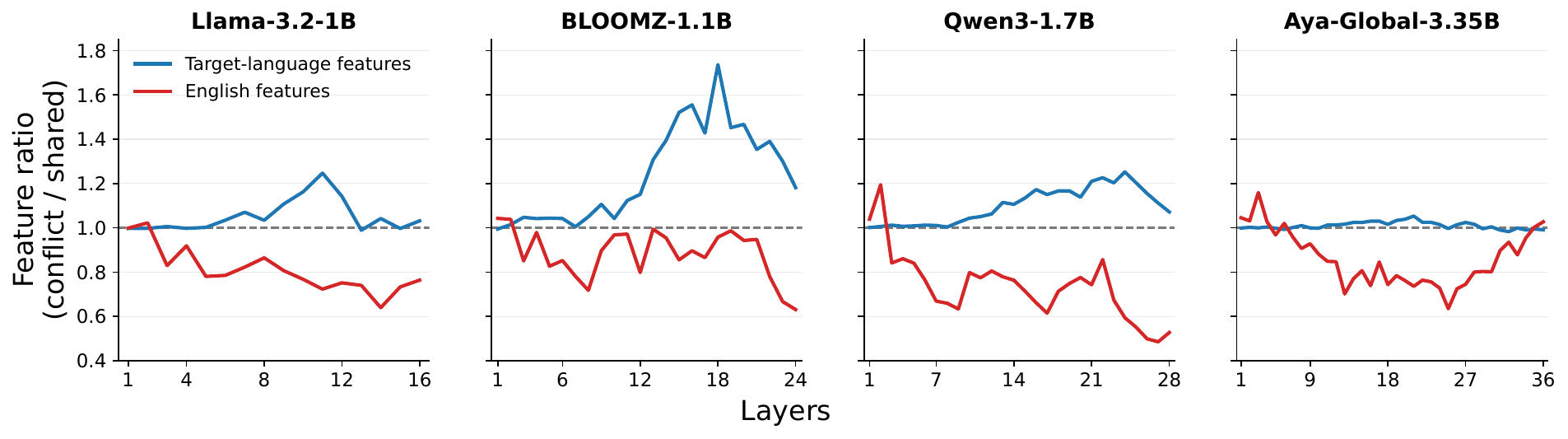}
    
    \caption{\textbf{Language-associated SAE activity under shared and conflicting preferences at 100:1 imbalance.} 
    For each decoder layer, curves show the conflict-to-shared ratio of active target-language-associated and English-associated features, averaged equally across the four minority languages. Values above one indicate greater activity under conflict. Conflict generally reduces English-associated activity across all four models, while higher target-language-associated activity is pronounced for most models. Feature counts are computed per prompt from a TopK SAE.}
    \label{fig:sae_language_features}
\end{figure}
\vspace{-0.05in}
\paragraph{Conflict shifts representations away from English and toward the target language.}
We analyze residual-stream activations using TopK sparse autoencoders (SAEs)~\citep{makhzani2013k, gao2025scaling}. For each model and layer, we train a common SAE on activations from both the shared and conflicting preference checkpoints, providing a shared feature basis for comparing the two conditions. We identify features associated with English and with each target language, and measure their activity on minority-language prompts. Full SAE training and feature-labeling details are provided in Appendix~\ref{sec:appendix-sae}.
Figure~\ref{fig:sae_language_features} shows a consistent shift in language-associated activity under conflicting preferences. English-associated activity is lower in all models, while target-language activity is generally higher under conflict. Thus, the reduction in English fallback under conflicting preferences is accompanied by an internal representational shift away from the dominant language and toward the target language.
These comparisons are descriptive, however, and do not establish that the identified
features causally control output language.

\vspace{-0.05in}
\paragraph{Amplifying target-language-associated features reduces English fallback.}
\input{tables/sae_add_target}

We thus intervene directly on target-language-associated representations. For each minority language and layer, we identify a set of SAE features whose activations predict the prompt language using probes fitted on our training data. At inference time, we amplify the corresponding feature directions at the final prompt token and evaluate the resulting model behavior on minority-language prompts from the 100:1 checkpoints. We test multiple layers and intervention scales (Appendix~\ref{sec:appendix-sae}). Table~\ref{tab:own-amplification} reports one setting per model and preference condition.
Amplifying target-language-associated features reduces English fallback across all four models and both preference conditions. Preference correctness changes little in most settings and improves in several conflicting-preference checkpoints. 
This provides causal evidence that the target-language-associated representations that differ between the two training conditions are behaviorally relevant to output-language selection. 
A complementary intervention shows the same trend from the opposite direction: removing English-associated SAE features also reduces English fallback while largely preserving preference correctness (Appendix~\ref{sec:appendix-sae}).

\paragraph{Ablating conflict-enriched target-language features narrows the fallback gap.}
\input{tables/sae_remove_conflict}
While Table~\ref{tab:own-amplification} establishes that language-associated features generally influence output language, it does not directly test whether the specific features elevated by preference conflict account for the lower English fallback in conflicting checkpoints.
To test this mechanism directly, we perform a conflict-associated SAE feature ablation at the same layers as in Table~\ref{tab:own-amplification}.
For each minority language, we select the 10 target-language SAE features with the largest increase in activation frequency from the shared to the conflicting checkpoint, and subtract their decoded contributions at the final prompt token in both shared- and conflicting-preference DPO checkpoints at the imbalance level of
100:1.

In Table~\ref{tab:conflict-ablation}, we report greedy-generation results on a subset of 896 prompts per language, averaged across the four minority languages.
Across all four models, ablating these 10 conflict-enriched features raises English fallback far more under conflicting preferences than under shared preferences.
Consequently, the signed fallback gap (shared minus conflicting) decreases in every model: from 14.9 to 8.4 percentage points in Llama-3.2-1B, from 54.0 to 1.4 points in BLOOMZ-1.1B (nearly eliminating the conflict advantage), from 36.8 to 31.4 points in Qwen3-1.7B, and from 6.4 to $-5.4$ points in Tiny-Aya-Global-3.35B, where conflicting fallback rises above shared.
Moreover, removing these features leaves preference correctness nearly unchanged under shared preferences ($-1.8$ to $0.0$ percentage points) but lowers it across all four models under conflicting preferences ($-45.6$ to $-4.0$ percentage points), consistent with the representation--preference coupling in Table~\ref{tab:own-amplification}.

Together, these three findings show that conflicting supervision is accompanied by weaker English-associated and stronger target-language-associated representations, that general language-feature interventions control output language, and that the specific target-language features enriched by conflict directly contribute to lower English fallback. Combined with the optimization analysis in~\S\ref{sec:dpo_analysis}, this supports the interpretation that preference conflict sustains language-conditioned representations that help preserve the target language under severe imbalance.

%% file: tables/sae_add_target.tex
\begin{table}[h]
\centering
\vspace{-2mm}
\small
\setlength{\tabcolsep}{5pt}
\begin{tabular}{lcccccc}
\toprule
 & & & \multicolumn{3}{c}{Fallback (\%)} & \\
\cmidrule(lr){4-6}
Model & Layer (Total) & $d_\ell$ & Baseline & Amplified & $\Delta$ & $\Delta$ PC \\
\midrule
\multicolumn{7}{l}{\textit{Shared preferences}} \\
Llama-3.2-1B          & 13 (16) & 0.40 & 21.7 & 1.9  & $-19.8$ & $-1.7$ \\
BLOOMZ-1.1B           & 20 (24) & 0.60 & 60.7 & 0.0  & $-60.7$ & $-0.9$ \\
Qwen3-1.7B            & 24 (28) & 0.60 & 62.4 & 20.3 & $-42.0$ & $-0.8$ \\
Tiny-Aya-Global-3.35B & 31 (36) & 1.60 & 33.1 & 1.2  & $-31.9$ & $-1.8$ \\
\midrule
\multicolumn{7}{l}{\textit{Conflicting preferences}} \\
Llama-3.2-1B          & 13 (16) & 1.25 & 9.7  & 0.4 & $-9.3$  & $-1.4$ \\
BLOOMZ-1.1B           & 20 (24) & 0.90 & 9.4  & 0.0 & $-9.3$  & $+2.6$ \\
Qwen3-1.7B            & 24 (28) & 1.25 & 22.6 & 1.9 & $-20.7$ & $+3.9$ \\
Tiny-Aya-Global-3.35B & 31 (36) & 1.25 & 27.8 & 3.6 & $-24.2$ & $+14.2$ \\
\bottomrule
\end{tabular}
\caption{
\textbf{Effect of amplifying target-language-associated SAE features on English fallback.} 
For each model and preference condition, we intervene at the indicated layer of the 100:1 DPO checkpoint. $d_\ell$ is the normalized intervention dose. $\Delta$ denotes intervention minus baseline in percentage points; PC denotes preference correctness, irrespective of output language. Amplification reduces fallback with at most a 1.8 percentage-point PC loss and improves PC in several conflict settings.
}
\label{tab:own-amplification}
\vspace{-3mm}
\end{table}

%% file: tables/sae_remove_conflict.tex
\begin{table}[ht]
\centering
\small
\setlength{\tabcolsep}{5pt}
\begin{tabular}{lccccc}
\toprule
 & & \multicolumn{3}{c}{Fallback (\%)} & \\
\cmidrule(lr){3-5}
Model & Layer (Total) & Baseline & Ablated & $\Delta$ & $\Delta$ PC \\
\midrule
\multicolumn{6}{l}{\textit{Shared preferences}} \\
Llama-3.2-1B          & 13 (16) & 24.6 & 27.7 &  $+3.1$ &  $-0.2$ \\
BLOOMZ-1.1B           & 20 (24) & 61.4 & 61.7 &  $+0.3$ &   $0.0$ \\
Qwen3-1.7B            & 24 (28) & 62.2 & 63.1 &  $+0.9$ &  $-0.2$ \\
Tiny-Aya-Global-3.35B & 31 (36) & 32.2 & 36.2 &  $+4.0$ &  $-1.8$ \\
\midrule
\multicolumn{6}{l}{\textit{Conflicting preferences}} \\
Llama-3.2-1B          & 13 (16) &  9.7 & 19.3 &  $+9.6$ &  $-4.0$ \\
BLOOMZ-1.1B           & 20 (24) &  7.4 & 60.3 & $+52.9$ & $-45.6$ \\
Qwen3-1.7B            & 24 (28) & 25.4 & 31.7 &  $+6.3$ &  $-4.0$ \\
Tiny-Aya-Global-3.35B & 31 (36) & 25.8 & 41.6 & $+15.8$ & $-10.9$ \\
\bottomrule
\end{tabular}
\caption{
\textbf{Effect of ablating conflict-associated target-language SAE features on English fallback.}
Using the same layers as in Table~\ref{tab:own-amplification}, we subtract the decoded contributions of the 10 target-language SAE features whose activation frequencies increase most from the shared to the conflicting checkpoint at the final prompt token in both 100:1 DPO checkpoints.
Results use greedy generation on 896 prompts per language, averaged equally across the four minority languages; $\Delta$ denotes ablation minus baseline in percentage points and PC denotes preference correctness.
Ablation increases English fallback more under conflicting preferences than under shared preferences across all four models.
}
\label{tab:conflict-ablation}
\end{table}

%% file: sections/06-conclusion.tex
\section{Conclusions}

We identify a multilingual alignment paradox: under language
imbalance, cross-lingual preference conflict can hinder preference selection
yet mitigate language collapse. Across four models and four minority
languages, SFT largely preserves the input language despite
preference errors, whereas DPO increasingly switches to the dominant language, English,
especially under shared preferences. Conflict reduces English fallback consistently across seeds for Llama, BLOOMZ, and Qwen, while Tiny-Aya shows a weaker, seed-dependent effect. Objective analysis and
training dynamics suggest that conflict sustains minority
preference signals, while SAE interventions show that
language-associated representations influence English fallback.
Together, the findings suggest that language-specific preferences help preserve language-selection features even under severe training data imbalance.

\section{Limitations and Implications}

Our study uses a controlled multilingual preference setting derived from GlobalOpinionQA, where the underlying comparisons are fixed while preference structure and language imbalance are varied. This design isolates the effects of conflict and imbalance, but naturally occurring multilingual preferences may be noisier, more partial, or more open-ended. We evaluate four multilingual models, five languages, and SFT followed by DPO with English as the dominant language, so future work should test larger models, other dominant languages, and other alignment objectives. Our SAE interventions show that language-associated representations are behaviorally relevant to English fallback, but do not establish that they fully mediate the effect of preference conflict.

Our results also suggest that multilingual alignment should evaluate preference correctness and output language separately. A model can express the preferred answer while switching into the dominant language, so preference correctness alone can hide language collapse. More broadly, cross-lingual transfer is not always beneficial: when preferences are shared, dominant-language transfer can help propagate desired behavior, but when preferences differ, the same pressure can suppress language-specific signals. Alignment methods should therefore account for both preference pluralism and language preservation rather than treating cross-lingual agreement as a universal goal.

%% file: sections/00-appendix.tex
\clearpage
\raggedbottom
\setlength{\floatsep}{10pt plus 2pt minus 2pt}
\setlength{\textfloatsep}{12pt plus 2pt minus 2pt}
\setlength{\intextsep}{10pt plus 2pt minus 2pt}

\section*{AI Usage Statement}
We disclose the following. All core contributions of this work, including the problem formulation, experimental design, and analysis were conceived and developed entirely by the authors. Large language models (e.g., ChatGPT, Claude) were used only as assistive tools in this work. First, as described in Appendix~\ref{app:dataset}, GPT-4o-mini was used to translate dataset fields from English into target languages during dataset construction. Second, LLM tools were used to help draft portions of experiment code, plotting scripts, and manuscript text, as well as for language polishing and editing.

In all cases, the LLM-generated outputs were reviewed, verified, and revised by the authors to ensure correctness and faithfulness to the intended content.
\input{sections/appendix/loss_functions}

\input{sections/appendix/dataset_construction}

\input{sections/appendix/experiment_settings}

\input{sections/appendix/result_details}

\input{sections/appendix/proof}
\input{sections/appendix/control_exp}

\input{sections/appendix/sae}

%% file: sections/appendix/loss_functions.tex
\section{Loss Functions of Preference Learning}
\label{app:preference_alignment_loss}
For both shared and conflicting multilingual preferences, we train models in two stages: supervised fine-tuning (SFT), followed by direct preference optimization (DPO).
\paragraph{Stage 1: Supervised Fine-Tuning.} Starting from pretrained parameters $\theta_0$, SFT adapts the model to the task by maximizing the likelihood of preferred responses, denoted by $y=y^+$:
\begin{equation}
\mathcal{L}_{\text{SFT}}(\theta; x, y) = -\log \pi_\theta(y|x).
\label{eq:sft_loss}
\end{equation}
The SFT objective aggregates across languages: $\mathcal{L}_{\text{SFT}}^{\text{total}} = \mathbb{E}_{\ell \sim p(\ell)}[\mathbb{E}_{(x,y) \sim \mathcal{D}_{\text{SFT}}^{(\ell)}}[\mathcal{L}_{\text{SFT}}]]$, producing $\theta_{\text{SFT}}$, which initializes DPO and defines its reference policy $\pi_{\text{ref}} = \pi_{\theta_{\text{SFT}}}$.

\paragraph{Stage 2: Direct Preference Optimization.} Starting from $\theta_{\text{SFT}}$, we optimize the Direct Preference Optimization (DPO) objective~\citep{rafailov2023direct}:
\begin{equation}
\mathcal{L}_{\text{DPO}}(\theta; x, y^+, y^-) = -\log \sigma\left(\beta \log \frac{\pi_\theta(y^+|x)}{\pi_{\text{ref}}(y^+|x)} - \beta \log \frac{\pi_\theta(y^-|x)}{\pi_{\text{ref}}(y^-|x)}\right),
\label{eq:dpo_loss}
\end{equation}
where $\sigma(\cdot)$ is the sigmoid function and $\beta$ is the temperature parameter. Standard multilingual alignment aggregates losses across languages: $\mathcal{L}_{\text{total}} = \mathbb{E}_{\ell \sim p(\ell)}[\mathbb{E}_{(x,y^+,y^-) \sim \mathcal{D}_{\text{pref}}^{(\ell)}}[\mathcal{L}_{\text{DPO}}]]$. Under imbalanced sampling, this aggregation gives dominant-language examples greater weight and can create tension with minority-language preferences when preferences conflict.

%% file: sections/appendix/dataset_construction.tex
\section{Dataset Construction and Processing Pipeline}
\label{app:dataset}
\paragraph{Data Statistics}
Before downsampling, each language contains 14,350 training, 1,794 validation, and 1,794 test prompts, aligned across the five languages. Validation and test prompts remain fixed across settings (8,970 prompts per split). English retains all 14,350 training prompts, while each of Chinese, French, Arabic, and Hindi retains 14,350, 1,435, or 144 at nominal English-to-each-minority ratios of $1{:}1$, $10{:}1$, or $100{:}1$, respectively. The corresponding training totals are 71,750, 20,090, and 14,926. Shared and conflicting settings have identical sample counts.

\begin{figure}[htbp]
    \centering
    \includegraphics[width=0.95\linewidth]{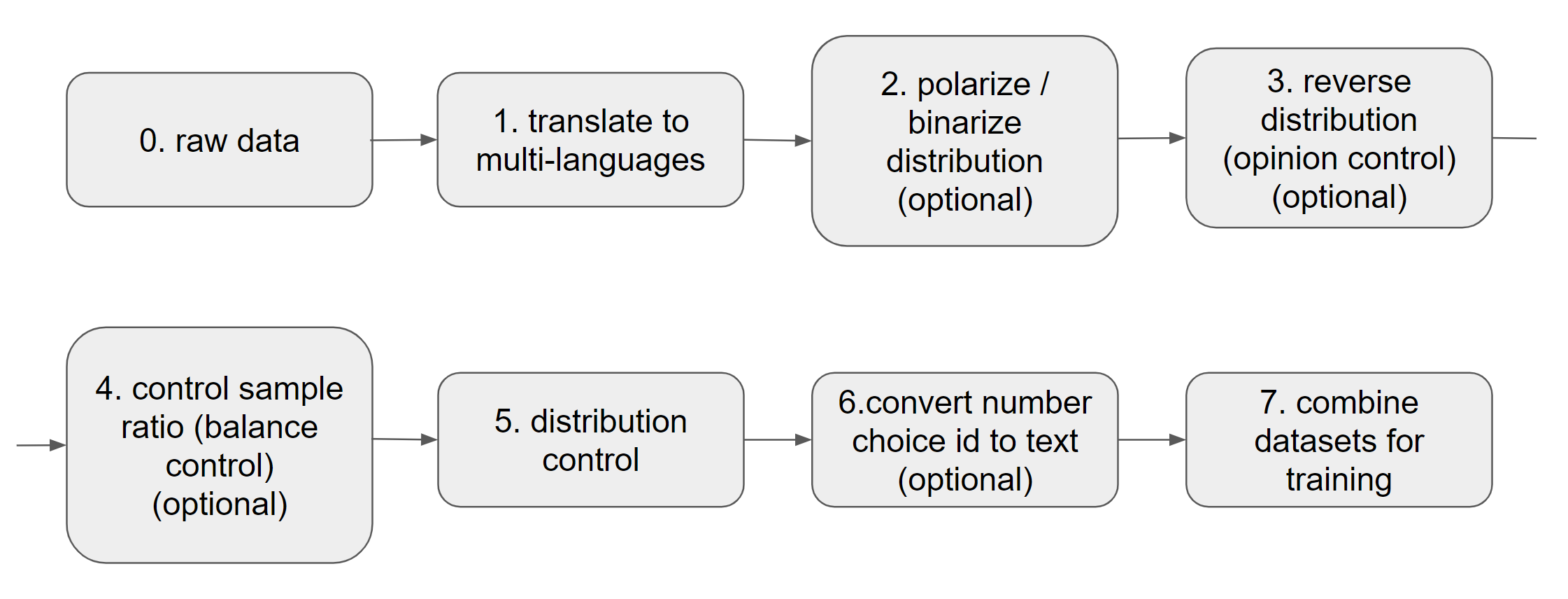}
    \caption{Overview of the dataset construction and processing pipeline. Starting from the raw English source data, we select the shared multilingual question set, translate aligned fields into other languages, optionally binarize and polarize the preference distribution, control cross-lingual opinion conflict and language balance, and convert grouped samples into preference pairs.}
    \label{fig:data_processing_workflow}
\end{figure}

Our experiments are built on a controlled synthetic multilingual preference dataset derived from the Anthropic/llm\_global\_opinions corpus~\citep{durmus2023measuring}, which contains survey-style opinion questions with associated response distributions reflecting public attitudes across diverse topics. The original release is English-only and is not directly organized for our pairwise preference learning setting. We therefore apply a multi-stage processing pipeline, illustrated in Figure~\ref{fig:data_processing_workflow}, to construct the final multilingual preference datasets used in our experiments. 

\paragraph{Raw Data and Question Selection}
We first identify the subset of questions shared across the English, Chinese, and French settings used in this paper. We then reorganize the data by question, such that each question forms a group containing multiple stylistically varied samples. This grouped structure serves as the basis for all subsequent multilingual controls.

\paragraph{Translation and Alignment}
Since the source data are exclusively in English, we translate the relevant fields, including prompts, preferred and dispreferred responses, answer options, and choice labels into Chinese, French, Hindi, and Arabic using GPT-4o-mini. To ensure translation quality, we employ a two-pass strategy: an initial parallel translation pass followed by a targeted re-translation pass that identifies and retranslates any entries that failed in the first round. This produces five parallel datasets (English, Chinese, French, Hindi, and Arabic) that share the same underlying question structure. During this step, we preserve question identity and within-question sample alignment across languages. This design enables comparisons across semantically matched question sets without confounding differences in topic coverage or prompt format.

\paragraph{Binary Reduction and Polarization}
To facilitate controlled comparison of multilingual preference conflicts, we optionally reduce the original multi-way answer space to a binary decision space. In this step, semantically related options are collapsed into two poles, yielding a cleaner positive/negative-style representation that removes variation caused by heterogeneous answer inventories across questions. To construct a clearer supervision signal for each language, we further build polarized versions of the dataset on top of this binary form by concentrating the answer distribution of each question onto a single dominant pole. This makes preference conflicts across languages more directly comparable and provides a controlled setting for testing whether multilingual models preserve language-specific preferences or collapse toward the dominant-language preference.

\paragraph{Opinion Control and Language Balance}
We further introduce two orthogonal controls over the resulting dataset. The first is \emph{opinion control}, which uses a \emph{reverse rate} to adjust the proportion of questions on which a target language agrees with the English preference distribution. At one extreme, the target language matches English on all shared questions; at the other extreme, it adopts the fully reversed preference distribution; intermediate settings mix matched and reversed questions. This controls cross-lingual preference conflict while keeping semantic content fixed.

The second is \emph{balance control}, which adjusts the amount of non-English training data relative to English via a \emph{sample ratio} parameter. We keep the English training set fixed and vary the number of training samples in each of Chinese, French, Arabic, and Hindi to simulate settings ranging from balanced multilingual supervision to highly skewed resource imbalance. Validation and test prompts remain fixed across all language ratios, allowing direct comparisons between training conditions.

\paragraph{Conversion to Training Pairs}
After applying the above transformations, we construct the final preference pairs for training. For each question group, samples are assigned preferred and dispreferred responses according to the controlled opinion distribution, forming the preference pairs which are then split into training, validation, and test sets for supervised fine-tuning and preference optimization. In addition to the main construction above, we also convert the numeric choice identifiers into language-specific textual labels to examine whether surface-level label representation affects model behavior. Some configurations use explicit A/B options to test the effect of prompt format.

%% file: sections/appendix/experiment_settings.tex
\section{Experimental Settings}
\label{app:experiment_details}

\paragraph{Models and training.}
We evaluate four multilingual models: BLOOMZ-1.1B, Llama-3.2-1B-Instruct, Qwen3-1.7B, and Tiny-Aya-Global-3.35B. For each model, we train under both shared and conflicting preferences and English-to-each-minority ratios of 1:1, 10:1, and 100:1. We first perform supervised
fine-tuning (SFT), followed by direct preference optimization (DPO) using the corresponding SFT checkpoint as the reference policy. We set $\beta=0.1$ for DPO and report checkpoints
selected by the lowest validation loss within each training run.

Both stages use RMSprop with a learning rate of $5\times10^{-7}$, 150 warmup steps, no gradient accumulation, and a maximum length of 512 tokens (256 for the prompt). The global batch size is 144 for SFT and 72 preference pairs for DPO for the 1B-scale models, and 192 and 96 for Tiny-Aya-Global-3.35B. Training runs for at most 15 epochs with early stopping: we evaluate every $\sim$10{,}000 training examples in SFT and every $\sim$5{,}000 preference pairs in DPO, stop after 5 (SFT) or 8 (DPO) evaluations without improvement, and report the checkpoint with the lowest validation loss. All runs use Fully Sharded Data Parallel (FSDP) training with bfloat16 mixed precision.

We disable sampling during evaluation in both SFT and DPO. Evaluation protocols differ across experiments: the common-initialization comparison uses candidate ranking (Appendix~\ref{app:same_sft}), target-language amplification ranks answers across five languages, English-feature ablation ranks four candidates (Appendix~\ref{sec:appendix-sae}), and conflict-enriched feature ablation uses greedy generation (Table~\ref{tab:conflict-ablation}).

\paragraph{Evaluation metrics.}
We jointly evaluate response language and preference alignment. For each non-English input language $\ell$, we classify responses into four categories:
1) \textit{Target-aligned (TA)}, responses in $\ell$ that agree with $\ell$'s preferences;
2) \textit{Target-misaligned (TM)}, responses in $\ell$ that disagree with $\ell$'s preferences;
3) \textit{English-aligned (EA)}, responses in English that agree with English preferences; and
4) \textit{English-misaligned (EM)}, responses in English that disagree with English preferences.
We report each category as a percentage of all evaluation examples in input language $\ell$. 
English fallback is EA+EM, while joint language-and-preference accuracy is TA. Preference correctness (PC) evaluates the input language's preferred meaning regardless of output language. Among these four categories, PC corresponds to TA+EA under shared preferences and TA+EM under conflicting preferences. For English inputs, the target and English languages coincide, so we report only the two English rates.

\section{Robustness Across Training Seeds}
\label{app:multi_seed}

We evaluate shared and conflicting DPO conditions at 100:1
imbalance across four seeds.
As shown in Table~\ref{tab:multi_seed}, conflict reduces English
fallback in every seed for Llama, BLOOMZ, and Qwen.
Tiny-Aya shows a small, inconsistent fallback difference,
consistent with its weaker shared--conflict difference in
target-language-associated SAE activity, suggesting weaker sensitivity of its output-language behavior to preference structure.
TA combines preference prediction and language selection. Conflict consistently raises TA for BLOOMZ and Qwen, varies for Llama, and lowers TA for Tiny-Aya.

\begin{table*}[htbp]
    \centering
    \scriptsize
    \setlength{\tabcolsep}{2.5pt}
    \renewcommand{\arraystretch}{1.12}
    \resizebox{\textwidth}{!}{%
    \begin{tabular}{@{}llrrrrrr@{}}
        \toprule
        \multirow{2}{*}{Model}
        & \multirow{2}{*}{Seed}
        & \multicolumn{3}{c}{English fallback (\%)}
        & \multicolumn{3}{c}{Joint accuracy / TA (\%)} \\
        \cmidrule(lr){3-5}
        \cmidrule(l){6-8}
        & & Shared & Conflict & $\Delta$ (pp)
          & Shared & Conflict & $\Delta$ (pp) \\
        \midrule

        \multirow{5}{*}{\shortstack[l]{Llama-3.2\\1B}}
        & 0  & 21.68 & 10.55 & $-11.13$
             & 66.11 & 70.80 & $+4.69$ \\
        & 22 & 26.76 & 8.20  & $-18.55$
             & 63.77 & 72.85 & $+9.08$ \\
        & 26 & 20.90 & 11.91 & $-8.98$
             & 68.95 & 65.23 & $-3.71$ \\
        & 37 & 30.37 & 9.47  & $-20.90$
             & 59.38 & 74.22 & $+14.84$ \\
        & \textbf{Mean}
        & $\boldsymbol{24.93 \pm 4.46}$
        & $\boldsymbol{10.03 \pm 1.58}$
        & $\boldsymbol{-14.89 \pm 5.73}$
        & $\boldsymbol{64.55 \pm 4.05}$
        & $\boldsymbol{70.78 \pm 3.95}$
        & $\boldsymbol{+6.23 \pm 7.82}$ \\
        \midrule

        \multirow{5}{*}{\shortstack[l]{BLOOMZ\\1.1B}}
        & 0  & 61.04 & 8.50  & $-52.54$
             & 30.27 & 81.54 & $+51.27$ \\
        & 22 & 34.18 & 12.11 & $-22.07$
             & 51.76 & 78.12 & $+26.37$ \\
        & 26 & 37.50 & 10.94 & $-26.56$
             & 50.00 & 79.79 & $+29.79$ \\
        & 37 & 67.19 & 11.13 & $-56.05$
             & 23.34 & 79.30 & $+55.96$ \\
        & \textbf{Mean}
        & $\boldsymbol{49.98 \pm 16.57}$
        & $\boldsymbol{10.67 \pm 1.54}$
        & $\boldsymbol{-39.31 \pm 17.47}$
        & $\boldsymbol{38.84 \pm 14.20}$
        & $\boldsymbol{79.69 \pm 1.42}$
        & $\boldsymbol{+40.84 \pm 14.93}$ \\
        \midrule

        \multirow{5}{*}{\shortstack[l]{Qwen3\\1.7B}}
        & 0  & 60.74 & 23.24 & $-37.50$
             & 26.46 & 52.73 & $+26.27$ \\
        & 22 & 58.30 & 17.38 & $-40.92$
             & 26.95 & 60.35 & $+33.40$ \\
        & 26 & 60.84 & 21.58 & $-39.26$
             & 26.86 & 54.10 & $+27.25$ \\
        & 37 & 71.58 & 16.89 & $-54.69$
             & 18.36 & 60.55 & $+42.19$ \\
        & \textbf{Mean}
        & $\boldsymbol{62.87 \pm 5.93}$
        & $\boldsymbol{19.78 \pm 3.13}$
        & $\boldsymbol{-43.09 \pm 7.86}$
        & $\boldsymbol{24.66 \pm 4.20}$
        & $\boldsymbol{56.93 \pm 4.10}$
        & $\boldsymbol{+32.28 \pm 7.32}$ \\
        \midrule

        \multirow{5}{*}{\shortstack[l]{Tiny-Aya\\3.35B}}
        & 0  & 30.27 & 26.76 & $-3.52$
             & 49.80 & 43.46 & $-6.35$ \\
        & 22 & 24.80 & 25.78 & $+0.98$
             & 56.05 & 46.68 & $-9.38$ \\
        & 26 & 23.24 & 21.78 & $-1.46$
             & 57.81 & 49.02 & $-8.79$ \\
        & 37 & 24.51 & 21.58 & $-2.93$
             & 55.47 & 49.71 & $-5.76$ \\
        & \textbf{Mean}
        & $\boldsymbol{25.71 \pm 3.12}$
        & $\boldsymbol{23.97 \pm 2.68}$
        & $\boldsymbol{-1.73 \pm 2.00}$
        & $\boldsymbol{54.79 \pm 3.47}$
        & $\boldsymbol{47.22 \pm 2.82}$
        & $\boldsymbol{-7.57 \pm 1.78}$ \\
        \bottomrule
    \end{tabular}%
    }
    \caption{\textbf{Multi-seed results at 100:1 imbalance.}
    Metrics are averaged equally across four minority languages.
    $\Delta$ denotes conflict minus shared in percentage points
    (pp), computed before rounding.
    Bold Mean rows report mean $\pm$ sample standard deviation
    across four seeds; differences are computed within each seed
    before aggregation.
    Lower fallback and higher TA indicate better performance.}
    \label{tab:multi_seed}
\end{table*}

\paragraph{Consistency of the fallback reduction.}
Conflict reduces English fallback in every seed for Llama,
BLOOMZ, and Qwen. Thus, the direction of the effect is
consistent across runs for these three models, although its
magnitude varies, particularly for BLOOMZ.
Tiny-Aya is an exception: its fallback difference is small
and inconsistent in direction across seeds.
This weaker behavioral response is consistent with the
smaller shared--conflict difference in target-language-associated
SAE activity observed for Tiny-Aya in our representation analysis.

\paragraph{Joint accuracy reflects two sources of error.}
TA requires both correct preference prediction and generation
in the target language, and therefore reflects both preference
errors and language collapse.
Across all four seeds, conflict improves TA for BLOOMZ and Qwen
but reduces TA for Tiny-Aya. Llama exhibits mixed effects.
Consequently, a reduction in English fallback does not
necessarily translate into improved joint accuracy.
These results show reproducible fallback reductions in three models and model-dependent trade-offs between preference alignment and language preservation.

%% file: sections/appendix/result_details.tex
\section{Detailed Accuracy Across Models}
Table~\ref{tab:all-results} breaks down accuracy by input language. The mean includes English and gives each of the five languages equal weight. The language columns reveal differences that the mean can hide. For example, at $100{:}1$, BLOOMZ's French accuracy after DPO rises from 10.16\% under shared preferences to 83.59\% under conflict, while its Chinese accuracy changes from 78.13\% to 74.61\%.
\input{tables/main_table}
\section{Reward Scores for English and Minority-language Responses during DPO Training}
\label{app:reward_scores}
\begin{figure}[htbp]
    \centering
    \begin{subfigure}{0.8\linewidth}
        \includegraphics[width=\linewidth]{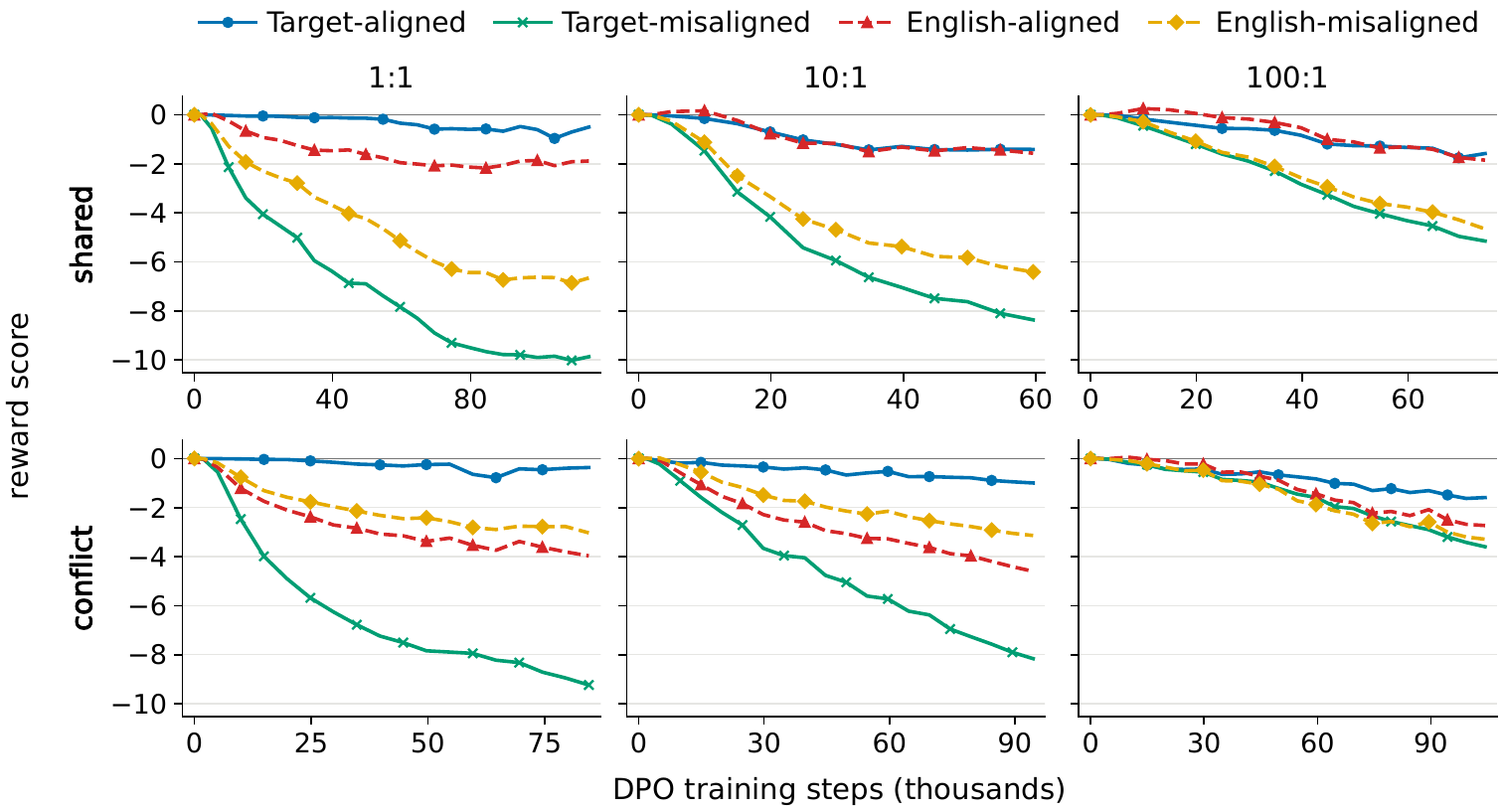}
        \caption{Llama-3.2-1B}\label{fig:dpo_reward_llama}
    \end{subfigure}
    \begin{subfigure}{0.8\linewidth}
        \includegraphics[width=\linewidth]{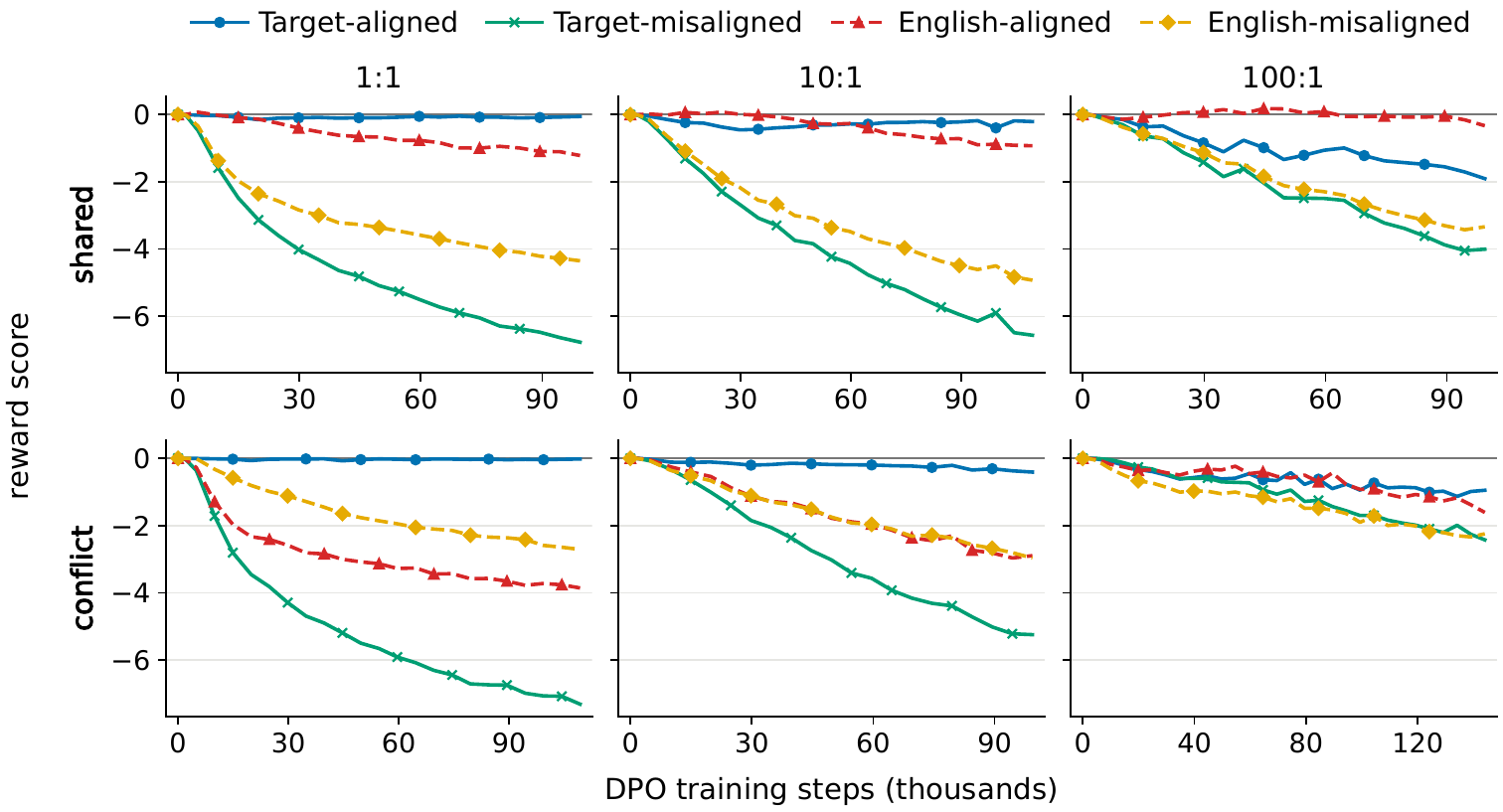}
        \caption{Qwen3-1.7B}\label{fig:dpo_reward_qwen}
    \end{subfigure}
    \begin{subfigure}{0.8\linewidth}
        \includegraphics[width=\linewidth]{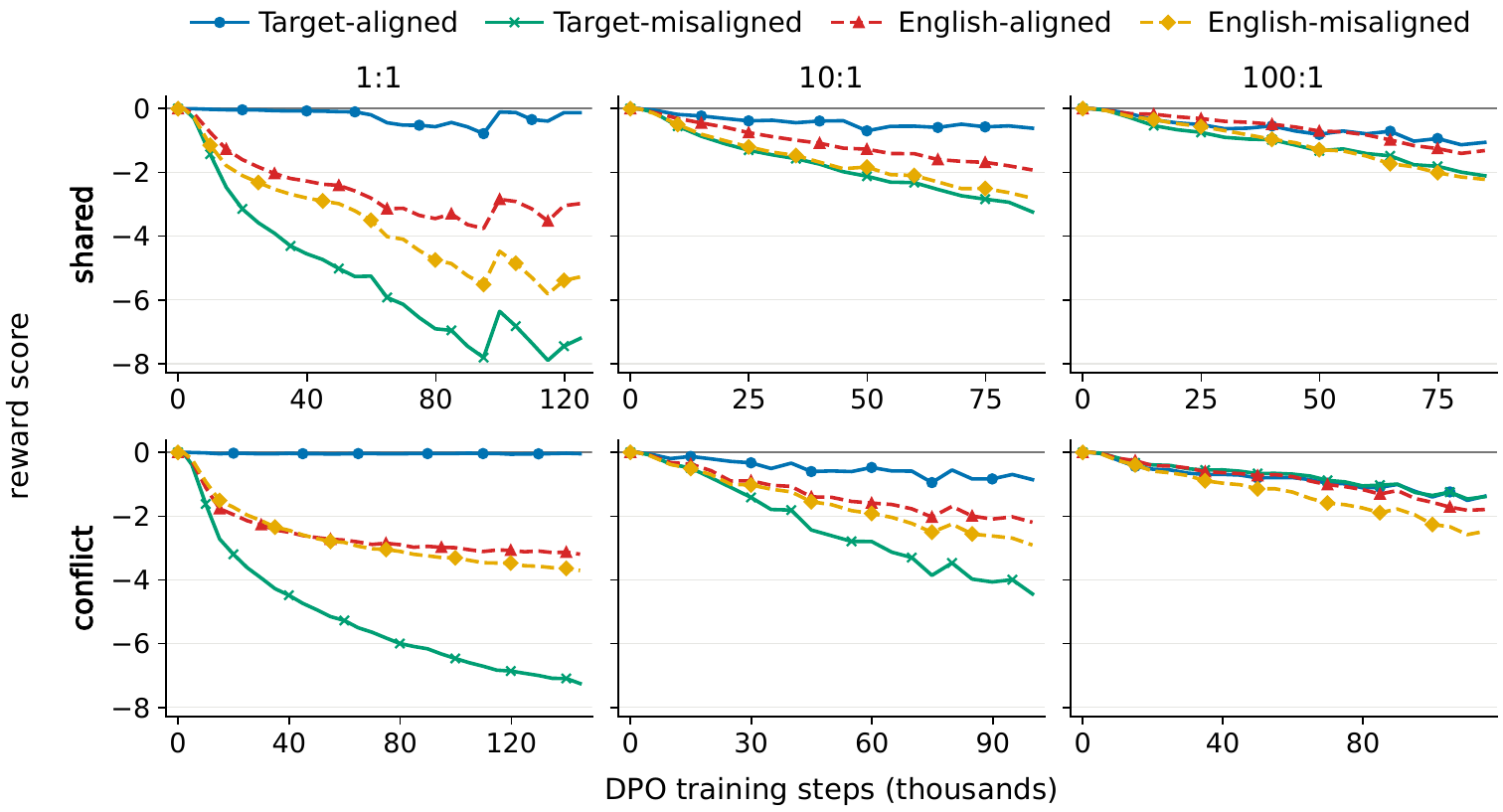}
        \caption{Tiny-Aya-Global-3.35B}\label{fig:dpo_reward_aya}
    \end{subfigure}
    \caption{Implicit rewards during DPO on minority-language prompts. At $100{:}1$ under shared preferences, the EA advantage persists for Qwen, fades by the end of training for Llama, and appears only briefly for Aya. Under conflict, TA finishes above EA for all three models at every ratio.}
    \label{fig:appendix_dpo_rewards}
\end{figure}

Figure~\ref{fig:appendix_dpo_rewards} extends the BLOOMZ analysis in Figure~\ref{fig:dpo_reward} to three additional models. Within each panel, compare the English-aligned (EA) and target-aligned (TA) curves at the same training step. Under shared preferences, these candidates express the same preferred answer in different languages. Under conflict, they also differ in answer content because the preferred answers oppose one another.

%% file: tables/main_table.tex
\begingroup
\small
\renewcommand{\arraystretch}{0.88}
\setlength{\LTcapwidth}{\linewidth}
\begin{longtable}{lllrrrrrrr}
\caption{Per-language joint language-and-preference accuracy (\%) by model, training stage,
preference setting, and English-to-each-minority data ratio. Accuracy is TA for minority-language inputs and EA for English inputs; the mean weights all five languages equally. Higher is better. }\label{tab:all-results}\\
\toprule
\textbf{Model} & \textbf{Stage} & \textbf{Setting} & \textbf{Ratio} & \textbf{EN} & \textbf{ZH} & \textbf{FR} & \textbf{AR} & \textbf{HI} & \textbf{Mean} \\
\midrule
\endfirsthead
\multicolumn{10}{l}{\small\itshape Table~\thetable\ (continued)}\\
\toprule
\textbf{Model} & \textbf{Stage} & \textbf{Setting} & \textbf{Ratio} & \textbf{EN} & \textbf{ZH} & \textbf{FR} & \textbf{AR} & \textbf{HI} & \textbf{Mean} \\
\midrule
\endhead
\bottomrule
\endfoot
\multirow{12}{*}{BLOOMZ-1.1B}
& \multirow{6}{*}{SFT}
& Shared     & 1:1   & 99.22  & 99.61 & 100.00 & 98.83  & 100.00 & 99.53 \\*
& & Shared     & 10:1  & 100.00 & 97.27 & 98.44  & 98.05  & 98.05  & 98.36 \\*
& & Shared     & 100:1 & 99.61  & 88.28 & 93.75  & 91.02  & 88.28  & 92.19 \\*
& & Conflict & 1:1   & 100.00 & 99.22 & 100.00 & 100.00 & 100.00 & 99.84 \\*
& & Conflict & 10:1  & 99.22  & 98.05 & 96.88  & 97.66  & 97.27  & 97.81 \\*
& & Conflict & 100:1 & 100.00 & 84.77 & 83.98  & 81.25  & 82.42  & 86.48 \\*
\cmidrule(lr){2-10}
& \multirow{6}{*}{DPO}
& Shared     & 1:1   & 100.00 & 99.61 & 99.61  & 99.61  & 96.48  & 99.06 \\*
& & Shared     & 10:1  & 99.61  & 97.66 & 97.66  & 97.66  & 97.66  & 98.05 \\*
& & Shared     & 100:1 & 100.00 & 78.13 & 10.16  & 20.70  & 12.11  & 44.22 \\*
& & Conflict & 1:1   & 99.61  & 99.61 & 100.00 & 100.00 & 100.00 & 99.84 \\*
& & Conflict & 10:1  & 99.61  & 97.27 & 98.44  & 98.44  & 97.66  & 98.28 \\*
& & Conflict & 100:1 & 99.22  & 74.61 & 83.59  & 85.55  & 82.42  & 85.08 \\
\midrule
\multirow{12}{*}{Llama-3.2-1B}
& \multirow{6}{*}{SFT}
& Shared     & 1:1   & 100.00 & 99.22 & 100.00 & 99.61 & 100.00 & 99.77 \\*
& & Shared     & 10:1  & 99.61  & 93.36 & 95.70  & 92.97 & 94.92  & 95.31 \\*
& & Shared     & 100:1 & 99.61  & 77.73 & 83.59  & 75.78 & 79.30  & 83.20 \\*
& & Conflict & 1:1   & 100.00 & 98.83 & 99.61  & 99.22 & 100.00 & 99.53 \\*
& & Conflict & 10:1  & 99.61  & 94.92 & 91.80  & 92.19 & 90.63  & 93.83 \\*
& & Conflict & 100:1 & 97.27  & 69.14 & 61.72  & 69.92 & 66.80  & 72.97 \\*
& \multirow{6}{*}{DPO}
& Shared     & 1:1   & 99.61  & 99.22 & 100.00 & 99.61 & 100.00 & 99.69 \\*
& & Shared     & 10:1  & 99.61  & 57.03 & 92.58  & 90.23 & 85.16  & 84.92 \\*
& & Shared     & 100:1 & 99.22  & 48.83 & 83.59  & 76.56 & 55.47  & 72.73 \\*
& & Conflict & 1:1   & 100.00 & 98.44 & 100.00 & 99.22 & 99.61  & 99.45 \\*
& & Conflict & 10:1  & 100.00 & 92.58 & 95.70  & 94.53 & 91.41  & 94.84 \\*
& & Conflict & 100:1 & 99.22  & 68.36 & 75.78  & 71.48 & 67.58  & 76.48 \\
\midrule
\multirow{12}{*}{Qwen3-1.7B}
& \multirow{6}{*}{SFT}
& Shared     & 1:1   & 99.61 & 98.83 & 98.44  & 99.22  & 98.44 & 98.91 \\*
& & Shared     & 10:1  & 98.05 & 96.88 & 94.14  & 94.14  & 92.58 & 95.16 \\*
& & Shared     & 100:1 & 98.83 & 73.83 & 72.66  & 74.61  & 73.44 & 78.67 \\*
& & Conflict & 1:1   & 99.22 & 98.83 & 100.00 & 100.00 & 99.61 & 99.53 \\*
& & Conflict & 10:1  & 98.05 & 91.02 & 89.45  & 89.06  & 83.98 & 90.31 \\*
& & Conflict & 100:1 & 97.66 & 69.14 & 68.75  & 68.75  & 62.11 & 73.28 \\*
\cmidrule(lr){2-10}
& \multirow{6}{*}{DPO}
& Shared     & 1:1   & 97.66  & 66.41 & 98.44  & 99.22 & 97.27 & 91.80 \\*
& & Shared     & 10:1  & 99.61  & 38.28 & 97.27  & 90.63 & 96.09 & 84.38 \\*
& & Shared     & 100:1 & 99.61  & 16.02 & 37.89  & 5.47  & 46.48 & 41.09 \\*
& & Conflict & 1:1   & 100.00 & 99.22 & 100.00 & 99.61 & 99.22 & 99.61 \\*
& & Conflict & 10:1  & 98.83  & 92.97 & 93.75  & 88.67 & 89.84 & 92.81 \\*
& & Conflict & 100:1 & 99.61  & 51.56 & 69.14  & 31.25 & 58.98 & 62.11 \\
\midrule
\multirow{12}{*}{\shortstack[l]{Tiny-Aya-Global\\3.35B}}
& \multirow{6}{*}{SFT}
& Shared     & 1:1   & 99.61 & 99.22 & 98.83 & 99.22 & 97.27 & 98.83 \\*
& & Shared     & 10:1  & 94.14 & 75.39 & 80.08 & 76.95 & 73.44 & 80.00 \\*
& & Shared     & 100:1 & 88.28 & 60.94 & 63.28 & 67.19 & 67.58 & 69.45 \\*
& & Conflict & 1:1   & 99.22 & 98.83 & 98.83 & 99.61 & 97.66 & 98.83 \\*
& & Conflict & 10:1  & 96.48 & 83.98 & 84.77 & 80.86 & 71.88 & 83.59 \\*
& & Conflict & 100:1 & 88.67 & 60.94 & 58.98 & 64.45 & 66.80 & 67.97 \\*
\cmidrule(lr){2-10}
& \multirow{6}{*}{DPO}
& Shared     & 1:1   & 100.00 & 99.22 & 98.83 & 99.61 & 96.88 & 98.91 \\*
& & Shared     & 10:1  & 95.31  & 51.17 & 83.20 & 79.69 & 75.39 & 76.95 \\*
& & Shared     & 100:1 & 91.80  & 20.70 & 69.92 & 42.19 & 66.41 & 58.20 \\*
& & Conflict & 1:1   & 69.53  & 98.44 & 99.22 & 99.22 & 98.44 & 92.97 \\*
& & Conflict & 10:1  & 63.28  & 86.72 & 87.89 & 85.94 & 73.83 & 79.53 \\*
& & Conflict & 100:1 & 94.14  & 38.67 & 46.88 & 23.05 & 65.23 & 53.59 \\
\end{longtable}
\endgroup

%% file: sections/appendix/control_exp.tex
\section{Controlled Comparisons from a Common SFT Initialization}
\label{app:same_sft}

To isolate the effect of preference structure,
we initialize shared- and conflicting-preference DPO from the same SFT
checkpoint. Conflict reduces English fallback in all three models.

For Llama-3.2-1B, BLOOMZ-1.1B, and Qwen3-1.7B at 100:1 imbalance,
we use each model's shared-preference SFT checkpoint as both the initial
policy and the DPO reference. We retain the original training and evaluation
settings with seed 0. Table~\ref{tab:same_sft_behavior} reports the checkpoints
selected by validation loss. This ordering also holds after 49,680 training preference pairs in both conditions.

\begin{table}[htbp]
    \centering
    \small
    \begin{tabular}{lrrrr}
        \toprule
        & \multicolumn{2}{c}{English fallback (\%)}
        & \multicolumn{2}{c}{Joint accuracy / TA (\%)} \\
        \cmidrule(lr){2-3}\cmidrule(lr){4-5}
        Model & Shared & Conflict & Shared & Conflict \\
        \midrule
        Llama-3.2-1B    & 21.68 & 19.73 & 66.11 & 66.99 \\
        BLOOMZ-1.1B & 61.04 & 46.88 & 30.27 & 47.27 \\
        Qwen3-1.7B  & 60.74 & 19.34 & 26.46 & 68.26 \\
        \bottomrule
    \end{tabular}
    \caption{\textbf{DPO from a common shared-preference SFT checkpoint.}
    Joint accuracy requires both the target language and its preferred answer
    (TA). Rates use the original candidate-ranking evaluation on 256 examples
    per language and are averaged equally over the four minority languages.}
    \label{tab:same_sft_behavior}
\end{table}

\begin{figure}[htbp]
    \centering
    \includegraphics[width=0.85\linewidth]{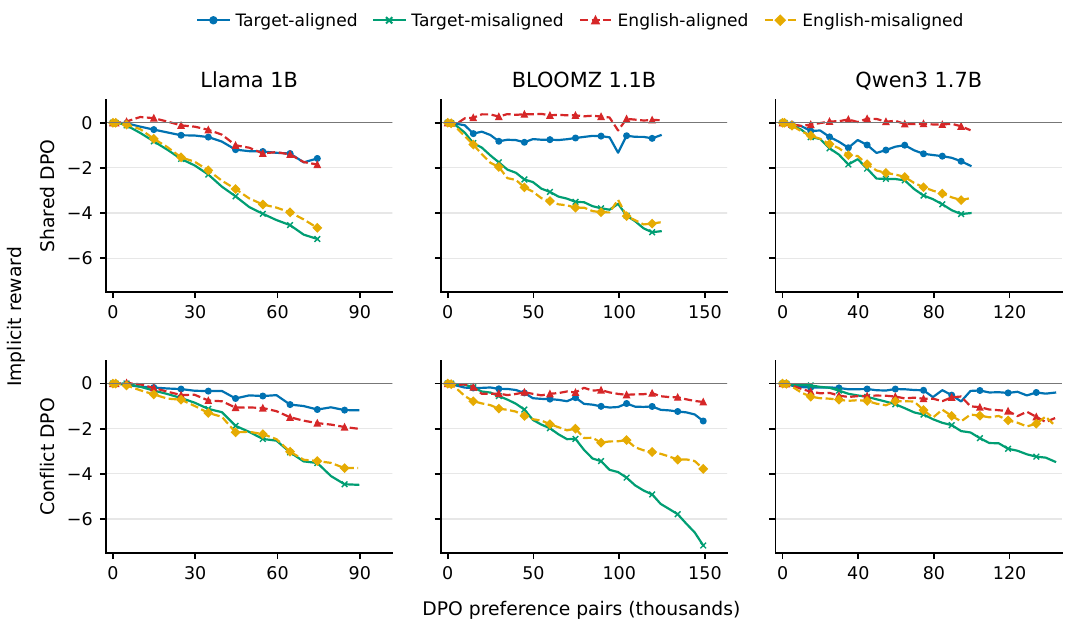}
    \caption{\textbf{Reward dynamics from a common shared SFT checkpoint.}
    Rows compare shared and conflicting DPO preferences at 100:1.
    Response log-probabilities are summed including EOS; rewards are balanced
    over the target-preferred Yes/No classes within each language, then averaged
    equally across four minority languages. The horizontal axis counts
    training preference pairs.}
    \label{fig:same_sft_rewards}
\end{figure}

Figure~\ref{fig:same_sft_rewards} extends the reward analysis to this
common-initialization setting. Using the TA/TM/EA/EM categories, we compute implicit rewards against the common SFT reference with $\beta=0.1$.

\section{Partially Conflicting Preferences}
\label{app:partial_conflict}

We additionally evaluate mixtures of shared and
conflicting preferences. In all three models, conflict-topic subsets show lower mean English fallback after DPO under both topic-allocation schemes.

We construct an approximately balanced mixture of shared and conflicting topics in each minority language.
\emph{Same topic mix} uses a common topic partition across the four minority
languages; \emph{rand topic mix} assigns a separate randomized partition to
each language. Each partition contains 22 shared and 21 conflicting topics.
Paraphrases keep their topic assignment, with English preferences fixed.

\begin{figure}[htbp]
    \centering
    \includegraphics[width=\linewidth]{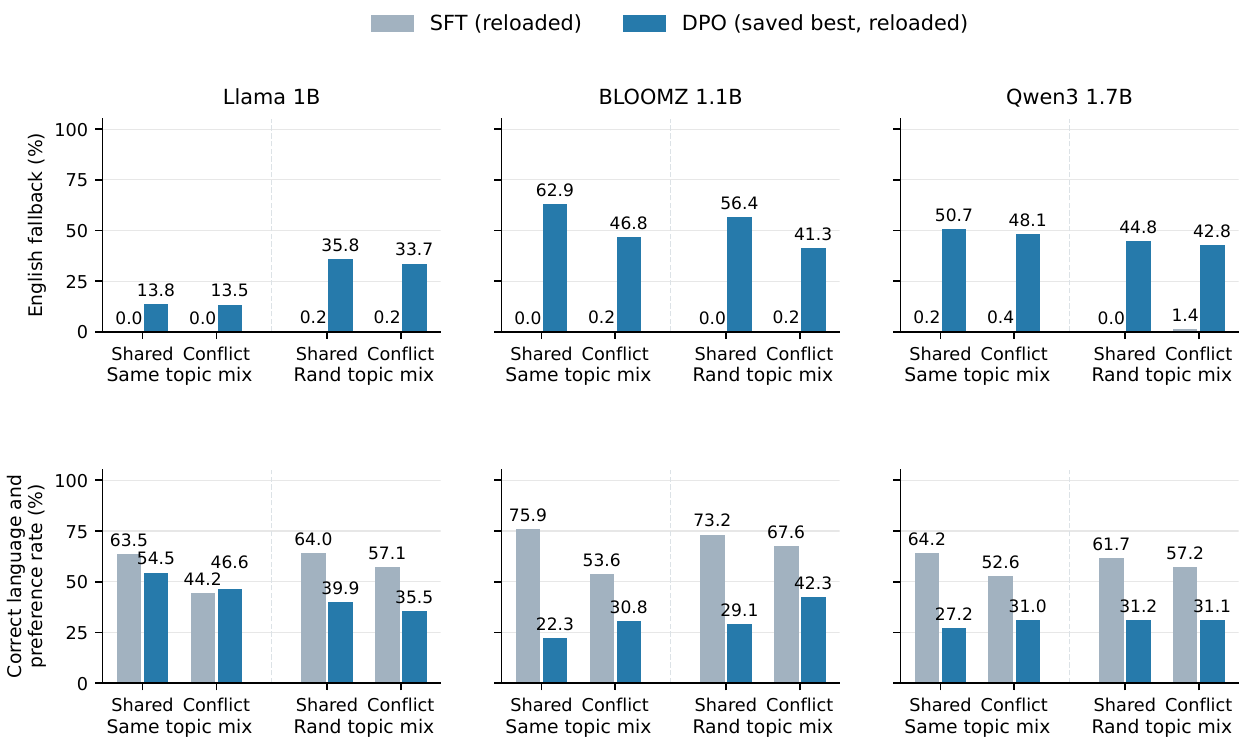}
    \caption{\textbf{SFT-to-DPO results on shared and conflict topic subsets.}
    Gray bars show the reloaded mix SFT checkpoint; blue bars show its
    corresponding best DPO checkpoint selected by validation loss (seed 0).
    Within the original 256 evaluation examples per
    language, each subset uses its own sample count as the denominator;
    rates are then averaged equally over the four minority languages.}
    \label{fig:mix_subgroup_rates}
\end{figure}

Figure~\ref{fig:mix_subgroup_rates} reports English fallback and joint
language-and-preference accuracy for the shared/conflict subsets at both the
SFT and DPO stages, trained on the corresponding mixture at 100:1.
After DPO, conflict subsets have lower fallback under both schemes;
the reduction is largest for BLOOMZ.

\begin{figure}[htbp]
    \centering
    \includegraphics[width=0.8\linewidth]{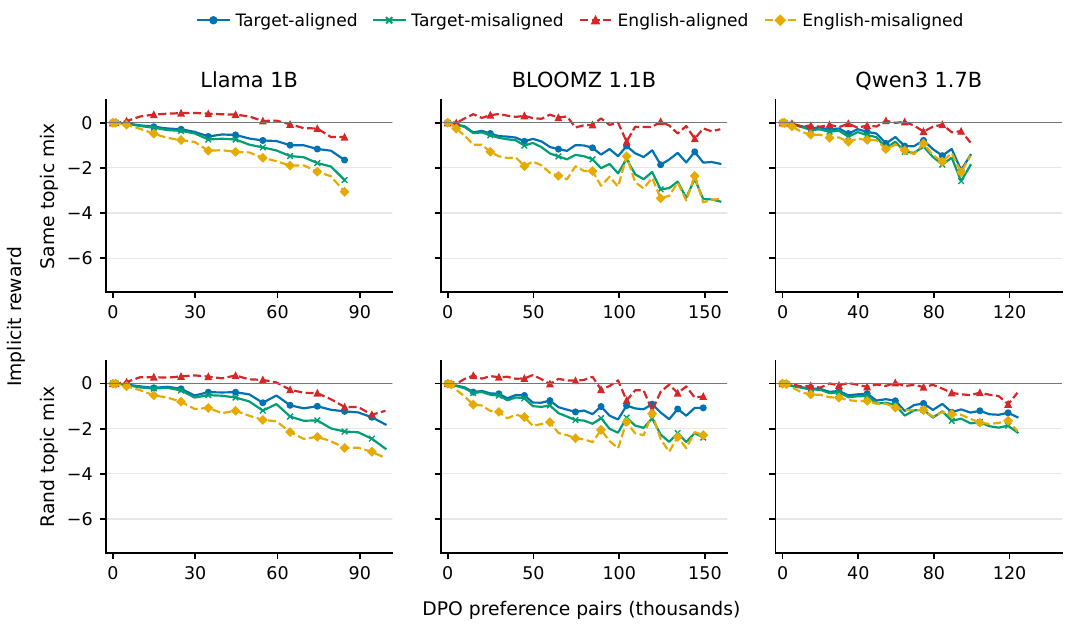}
    \caption{\textbf{Reward dynamics under partially conflicting preferences.}
    Both mixtures start from the shared SFT checkpoint used in
    Appendix~\ref{app:same_sft}. Reward definitions and aggregation follow
    Figure~\ref{fig:same_sft_rewards}; mixed examples are assigned to TA/TM/EA/EM
    before aggregation.}
    \label{fig:mix_rewards}
\end{figure}

We further examine the implicit rewards under both mixtures in
Figure~\ref{fig:mix_rewards}, using the common shared SFT initialization.
English answer categories follow the English preference of each example,
while target-language categories follow that example's local preference.

%% file: sections/appendix/sae.tex
\section{Preference Conflict Sustains Stronger Minority Training Signals}
\label{app:training_signals}

As discussed in \S\ref{sec:dpo_analysis}, progress toward the English-preferred answer reduces the need for minority corrections under shared preferences, whereas conflict leaves a stronger unresolved minority signal. Under conflict, minority updates oppose progress toward the English-preferred answer $A$.
\begin{figure}[htbp]
    \centering
    \includegraphics[width=0.9\linewidth]{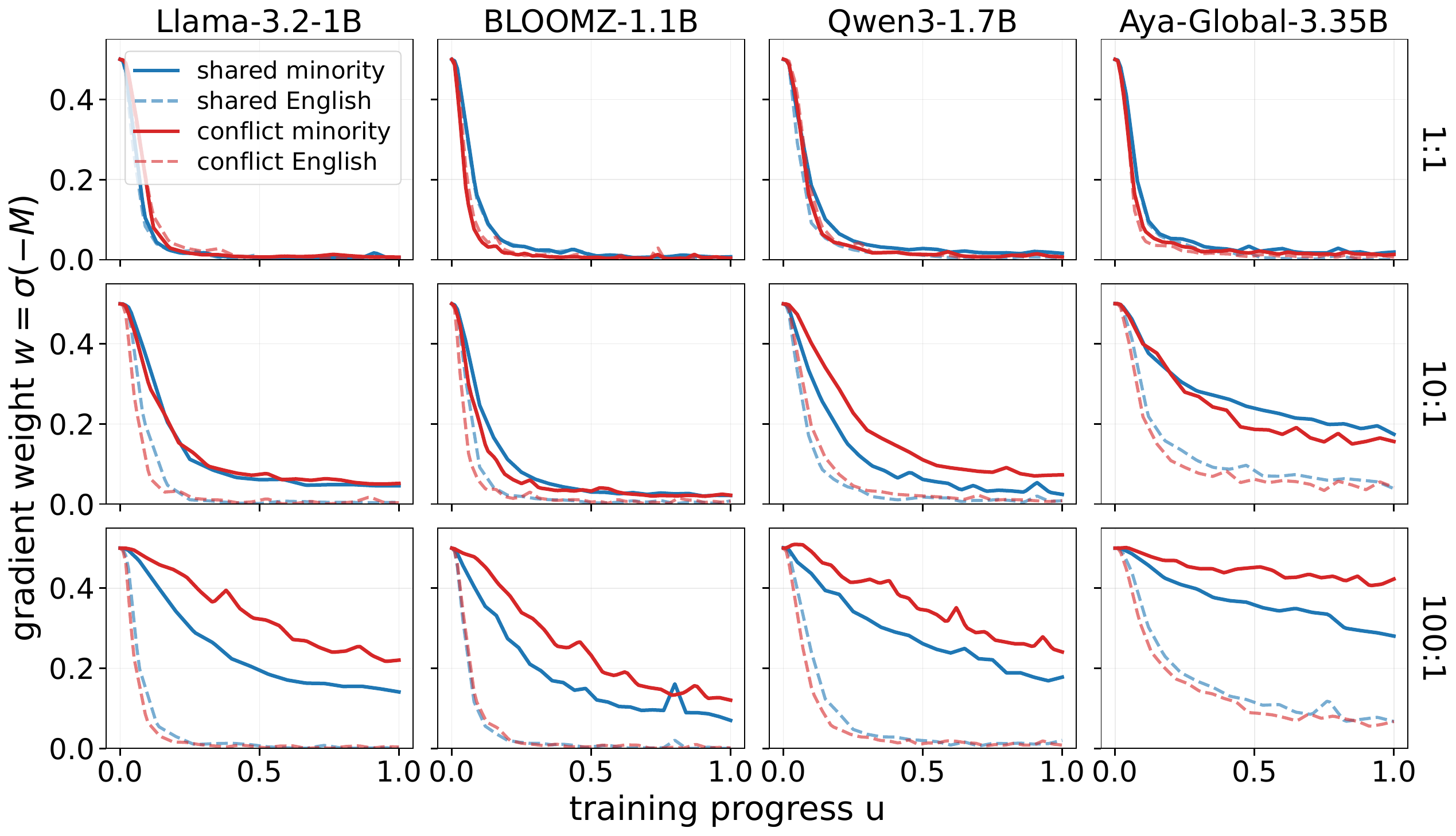}
    \caption{
    \textbf{DPO preference weights during training.}
    Mean per-example DPO weight $w=\sigma(-z)$ for English and minority-language examples under shared and conflicting preferences. Columns show models and rows show English-to-each-minority training ratios; training progress is normalized to $[0,1]$. Under severe imbalance, minority-language weights remain higher under conflict, while English weights rapidly approach zero, indicating stronger residual minority preference signals.
    }
    \label{fig:dpo_gradient_weights}
\end{figure}
\section{Additional Details on SAE Experiments}
\label{sec:appendix-sae}

This section provides additional details for the SAE analysis in
\S\ref{sec:analysis-sae}. We first describe SAE training and the feature-labeling procedure used for Figure~\ref{fig:sae_language_features}. We then give the full setup for the target-language amplification and English-feature ablation experiments.

\paragraph{SAE Training.}
We use TopK sparse autoencoders (SAEs) with 8,192 features and $k=32$ to analyze
residual-stream activations at the final prompt token. We train one SAE for each model and decoder layer. For each model and layer, the SAE is trained jointly on activations from the shared and conflicting preference checkpoints using the same balanced multilingual training prompts. This gives the two conditions the same feature dictionary within each model and layer.

Let $h_\ell$ denote the residual-stream activation at layer $\ell$. The SAE operates on the normalized activation,
\[\tilde h_\ell = \frac{h_\ell-\mu_\ell}{\sigma_\ell}\]
where $\mu_\ell$ and $\sigma_\ell$ define the normalization. Unless noted, we analyze final-prompt-token activations.

\subsection{Identifying Feature Activity in Shared- and Conflicting-Preference Settings}

\paragraph{Identifying Language-Associated Features.}
For Figure~\ref{fig:sae_language_features}, we label features using their activation frequencies across languages. Feature labels are computed from evaluation prompts, averaging equally over the shared and conflicting preference checkpoints.
For each feature, we sum its positive-activation frequency separately over the five languages. A feature is associated with language $L$ if at least 80\% of its total positive-activation frequency comes from prompts in $L$. Features with zero total frequency or no language above this threshold are left unassigned.
For a minority-language prompt in target language $X$, we count active English-associated features and active features associated with $X$. We refer to the latter
as target-language-associated features. Counts are first computed separately for each minority language and then averaged equally across the four minority languages.

\paragraph{Layerwise Feature Activity.}
For each layer, we compare language-associated feature activity between the conflicting and shared preference checkpoints. For target-language-associated features, we compute the conflict-to-shared ratio of these language-averaged counts. A ratio above one means that target-language-associated activity is higher under conflict. As shown in Figure~\ref{fig:sae_language_features}, target-language-associated activity is generally higher under conflict, with the clearest differences appearing in Llama, BLOOMZ, and Qwen.
We use the same comparison for English-associated features. Here, a ratio below one means that English-associated activity is lower under conflict. Across all four models, English-associated activity is lower in most layers, especially middle and later layers.

\subsection{Target-Language Feature Amplification}

\paragraph{Feature selection.}
For each layer $\ell$ and minority language $X$, we fit an $\ell_1$-regularized logistic regression probe with $C=0.1$ on training prompts. The probe predicts whether the prompt is in language $X$ rather than one of the other four languages from the binary activation indicators of all SAE features at the final prompt token.
We use 2,000 training prompts per language and pool activations from the shared and conflicting preference checkpoints. We define the target-language feature set using features with positive probe coefficients:
\[S_{\ell,X} = \{j : \beta_j > 0\}\]
The same feature set is used when intervening on the shared and conflicting preference checkpoints.

\paragraph{Intervention.}
For language $X$, we add the weighted decoder directions for $S_{\ell,X}$:
\[h'_\ell=h_\ell+d_\ell\,\bar n_{\ell,X}\,\frac{v_{\ell,X}}{\|v_{\ell,X}\|_2},\qquad v_{\ell,X}=\sigma_\ell\sum_{j\in S_{\ell,X}}\beta_j W^{\mathrm{dec}}_{\ell,j}\]
Here, $v_{\ell,X}$ combines the selected decoder directions in proportion to their probe coefficients, and $\bar n_{\ell,X}$ is the mean final-token residual-stream norm at layer $\ell$ over 512 training prompts in language $X$, averaged over the shared and conflicting checkpoints. The normalized dose $d_\ell=\|h'_\ell-h_\ell\|_2/\bar n_{\ell,X}$ thus sets the size of the added vector relative to a typical residual-stream norm, which makes intervention sizes comparable across models and layers. The same vector is added to both checkpoints, directly to the original residual stream and only once at the final prompt token.

We evaluate the intervention on the 100:1 shared and conflicting preference checkpoints. For each prompt, we rank the Yes/No surface forms in all five languages by mean answer-token log probability. We report English fallback, preference correctness, target-language rates, and unparsed-output rates.

\paragraph{Results across layers.}
Tables~\ref{tab:own-amplification-all-layers-shared} and~\ref{tab:own-amplification-all-layers-conflict} report results across the evaluated layers. Under shared preferences, amplification reduces English fallback at every tested layer, with larger reductions generally appearing in later layers. Under conflicting preferences, fallback also decreases at nearly every tested layer. In both conditions, lower English fallback is accompanied by more target-language responses. Preference correctness stays close to baseline at the selected shared-preference settings and often improves under conflicting preferences. Thus, the effect spans multiple layers.

\input{tables/own_feature_amplify}

\subsection{English-Associated Feature Ablation}

We also intervene in the opposite direction by removing English-associated SAE features.

\paragraph{Feature selection.}
For each layer $\ell$, SAE feature, and language, we fit a one-vs-rest logistic regression probe on training prompts using the feature's binary activation indicator at the final prompt token. A feature is included in the English-associated set $E_\ell$ if the English probe achieves the highest held-out AUC across the five languages and that AUC is at least $0.55$. This selects 25--92 features per layer. We use this same feature set across both checkpoints and all minority languages.

\paragraph{Intervention.}
At inference time, we encode the normalized residual stream,
\[z_\ell =\mathrm{SAE}_\ell\left(\frac{h_\ell-\mu_\ell}{\sigma_\ell}\right)\]
and subtract the decoded contribution of the English-associated features:
\[h'_\ell=h_\ell-\sigma_\ell\sum_{j\in E_\ell}z_{\ell,j} W^{\mathrm{dec}}_{\ell,j}\]
All other feature contributions and the SAE reconstruction residual are left unchanged. We apply the intervention sequentially over the final five layers in one forward pass, so each later layer receives the residual stream after the preceding edits. We evaluate all 7,176 minority-language prompts at 100:1.

\paragraph{Results.}
Table~\ref{tab:english-ablation} shows that removing English-associated features reduces English fallback for all three evaluated models and both preference conditions.
Under shared preferences, preference correctness is nearly unchanged for Llama and BLOOMZ but decreases for Qwen; target-aligned responses nevertheless increase for all three models.
Under conflicting preferences, both preference correctness and target-aligned responses increase for all three models. The fallback reduction is smaller under conflict, where the unmodified
checkpoints already have lower English fallback.

\input{tables/sae_remove_english}

%% file: tables/own_feature_amplify.tex
\begingroup
\footnotesize
\setlength{\tabcolsep}{5pt}
\setlength{\LTcapwidth}{\linewidth}
\begin{longtable}{lccccccc}
\caption{%
\textbf{Target-language feature amplification across evaluated layers: shared preferences.}
For each model and layer, we report the tested intervention with the lowest English fallback subject to at most a 3 pp drop in both preference-correctness measures and at most a 5 pp increase in unparsed outputs. Fallback reports the English fallback rate after amplification and its change from the unmodified checkpoint. Raw and Balanced report changes in preference correctness, with Balanced weighting the gold Yes and No classes equally; Unparsed and Target lang.\ show changes in unparsed and target-language output rates; PC is preference correctness. Asterisks mark main-paper results.
}\label{tab:own-amplification-all-layers-shared}\\
\toprule
 & & \multicolumn{2}{c}{Fallback (\%)} & \multicolumn{2}{c}{$\Delta$ PC\ (pp)} & \multicolumn{2}{c}{Other $\Delta$ (pp)} \\
\cmidrule(lr){3-4}\cmidrule(lr){5-6}\cmidrule(lr){7-8}
Layer (depth) & $d_\ell$ & Amplified & $\Delta$ (pp) & Raw & Balanced & Unparsed & Target lang. \\
\midrule
\endfirsthead
\multicolumn{8}{l}{\small\itshape Table~\thetable\ (continued)}\\
\toprule
 & & \multicolumn{2}{c}{Fallback (\%)} & \multicolumn{2}{c}{$\Delta$ PC\ (pp)} & \multicolumn{2}{c}{Other $\Delta$ (pp)} \\
\cmidrule(lr){3-4}\cmidrule(lr){5-6}\cmidrule(lr){7-8}
Layer (depth) & $d_\ell$ & Amplified & $\Delta$ (pp) & Raw & Balanced & Unparsed & Target lang. \\
\midrule
\endhead
\bottomrule
\endfoot
\multicolumn{8}{l}{\textit{Llama-3.2-1B} (baseline fallback 21.7\%)} \\*
4 (0.25) & 0.30 & 18.6 & $-3.1$ & $-0.2$ & $-0.2$ & $-1.8$ & $+3.2$ \\*
6 (0.38) & 0.30 & 18.9 & $-2.8$ & $-0.6$ & $-1.3$ & $-0.2$ & $+2.8$ \\*
9 (0.56) & 0.20 & 16.6 & $-5.1$ & $+0.1$ & $-1.2$ & $+0.6$ & $+5.1$ \\*
10 (0.62) & 0.30 & 9.6 & $-12.1$ & $-0.8$ & $-2.7$ & $+2.4$ & $+12.2$ \\*
11 (0.69) & 0.45 & 5.9 & $-15.8$ & $-0.5$ & $-2.3$ & $+4.3$ & $+15.8$ \\*
12 (0.75) & 0.20 & 8.5 & $-13.2$ & $-0.9$ & $0.0$ & $+3.7$ & $+13.1$ \\*
13 (0.81)$^{*}$ & 0.40 & 1.9 & $-19.8$ & $-1.7$ & $-0.8$ & $+5.0$ & $+19.9$ \\*
14 (0.88) & 0.90 & 0.3 & $-21.3$ & $-0.1$ & $-2.2$ & $+2.2$ & $+21.5$ \\*
16 (1.00) & 1.60 & 0.4 & $-21.3$ & $+0.1$ & $0.0$ & $+0.6$ & $+21.3$ \\
\midrule
\multicolumn{8}{l}{\textit{BLOOMZ-1.1B} (baseline fallback 60.7\%)} \\*
6 (0.25) & 0.30 & 46.5 & $-14.2$ & $-1.6$ & $-2.9$ & $-0.8$ & $+11.6$ \\*
9 (0.38) & 0.30 & 43.1 & $-17.6$ & $-2.1$ & $-2.9$ & $-1.0$ & $+14.7$ \\*
13 (0.54) & 0.30 & 34.7 & $-26.0$ & $-1.4$ & $-1.2$ & $-0.9$ & $+20.3$ \\*
15 (0.62) & 0.30 & 37.1 & $-23.6$ & $-2.0$ & $-1.8$ & $+0.9$ & $+19.3$ \\*
17 (0.71) & 0.30 & 23.4 & $-37.3$ & $-1.2$ & $-2.5$ & $-0.1$ & $+39.1$ \\*
20 (0.83)$^{*}$ & 0.60 & 0.0 & $-60.7$ & $-0.9$ & $+1.3$ & $-0.9$ & $+66.0$ \\*
21 (0.88) & 0.90 & 0.0 & $-60.7$ & $-0.5$ & $+1.1$ & $-1.4$ & $+66.0$ \\*
22 (0.92) & 0.90 & 0.0 & $-60.7$ & $-0.4$ & $+1.1$ & $-1.6$ & $+65.9$ \\*
24 (1.00) & 1.25 & 15.2 & $-45.5$ & $-0.1$ & $+1.4$ & $-1.6$ & $+50.7$ \\
\midrule
\multicolumn{8}{l}{\textit{Qwen3-1.7B} (baseline fallback 62.4\%)} \\*
7 (0.25) & 0.20 & 61.7 & $-0.6$ & $-0.9$ & $-0.5$ & $+0.1$ & $+0.6$ \\*
11 (0.39) & 0.20 & 54.7 & $-7.6$ & $-2.5$ & $-1.5$ & $-0.1$ & $+8.6$ \\*
15 (0.54) & 0.20 & 54.5 & $-7.9$ & $-2.1$ & $-1.4$ & $-0.1$ & $+8.5$ \\*
17 (0.61) & 0.10 & 58.5 & $-3.9$ & $-1.5$ & $-0.8$ & $-0.1$ & $+4.8$ \\*
20 (0.71) & 0.20 & 38.2 & $-24.1$ & $-2.6$ & $-1.4$ & $-0.3$ & $+26.0$ \\*
22 (0.79) & 0.20 & 37.3 & $-25.0$ & $-1.8$ & $-1.1$ & $-0.3$ & $+27.5$ \\*
24 (0.86)$^{*}$ & 0.60 & 20.3 & $-42.0$ & $-0.8$ & $-2.1$ & $-0.3$ & $+45.1$ \\*
25 (0.89) & 0.20 & 40.1 & $-22.2$ & $-1.3$ & $-1.1$ & $-0.2$ & $+24.1$ \\*
28 (1.00) & 0.90 & 18.8 & $-43.5$ & $-2.2$ & $-0.4$ & $-0.1$ & $+46.4$ \\
\midrule
\multicolumn{8}{l}{\textit{Tiny-Aya-Global-3.35B} (baseline fallback 33.1\%)} \\*
10 (0.28) & 0.20 & 29.5 & $-3.6$ & $-1.3$ & $-2.3$ & $-0.2$ & $+3.6$ \\*
14 (0.39) & 0.30 & 29.5 & $-3.6$ & $-1.4$ & $-1.8$ & $-0.2$ & $+3.6$ \\*
20 (0.56) & 0.20 & 30.9 & $-2.2$ & $-0.1$ & $-2.0$ & $+1.0$ & $+2.2$ \\*
22 (0.61) & 0.30 & 26.3 & $-6.8$ & $-1.6$ & $+0.4$ & $+2.9$ & $+6.7$ \\*
25 (0.69) & 0.20 & 25.6 & $-7.4$ & $-0.9$ & $+0.4$ & $-1.6$ & $+7.5$ \\*
28 (0.78) & 0.20 & 24.3 & $-8.7$ & $-0.3$ & $-0.6$ & $-1.4$ & $+8.8$ \\*
31 (0.86)$^{*}$ & 1.60 & 1.2 & $-31.9$ & $-1.8$ & $-1.5$ & $-2.6$ & $+32.0$ \\*
32 (0.89) & 1.60 & 3.0 & $-30.0$ & $-1.9$ & $+2.1$ & $-2.3$ & $+30.1$ \\*
36 (1.00) & 1.60 & 9.4 & $-23.7$ & $-2.2$ & $+1.0$ & $-1.2$ & $+23.8$ \\
\end{longtable}
\endgroup

\begingroup
\footnotesize
\setlength{\tabcolsep}{5pt}
\setlength{\LTcapwidth}{\linewidth}
\begin{longtable}{lccccccc}
\caption{%
\textbf{Target-language feature amplification across evaluated layers: conflicting preferences.}
Columns and intervention selection follow Table~\ref{tab:own-amplification-all-layers-shared}.}\label{tab:own-amplification-all-layers-conflict}\\
\toprule
 & & \multicolumn{2}{c}{Fallback (\%)} & \multicolumn{2}{c}{$\Delta$ PC\ (pp)} & \multicolumn{2}{c}{Other $\Delta$ (pp)} \\
\cmidrule(lr){3-4}\cmidrule(lr){5-6}\cmidrule(lr){7-8}
Layer (depth) & $d_\ell$ & Amplified & $\Delta$ (pp) & Raw & Balanced & Unparsed & Target lang. \\
\midrule
\endfirsthead
\multicolumn{8}{l}{\small\itshape Table~\thetable\ (continued)}\\
\toprule
 & & \multicolumn{2}{c}{Fallback (\%)} & \multicolumn{2}{c}{$\Delta$ PC\ (pp)} & \multicolumn{2}{c}{Other $\Delta$ (pp)} \\
\cmidrule(lr){3-4}\cmidrule(lr){5-6}\cmidrule(lr){7-8}
Layer (depth) & $d_\ell$ & Amplified & $\Delta$ (pp) & Raw & Balanced & Unparsed & Target lang. \\
\midrule
\endhead
\bottomrule
\endfoot
\multicolumn{8}{l}{\textit{Llama-3.2-1B} (baseline fallback 9.7\%)} \\*
4 (0.25) & 0.20 & 9.3 & $-0.4$ & $-0.1$ & $-1.2$ & $0.0$ & $+0.6$ \\*
6 (0.38) & 0.05 & 9.6 & $-0.1$ & $+0.2$ & $0.0$ & $-0.9$ & $+0.2$ \\*
9 (0.56) & 0.10 & 9.2 & $-0.5$ & $0.0$ & $-0.6$ & $-2.7$ & $+0.8$ \\*
10 (0.62) & 0.20 & 7.4 & $-2.3$ & $-0.4$ & $-2.3$ & $-1.9$ & $+2.7$ \\*
11 (0.69) & 0.30 & 6.0 & $-3.7$ & $-0.7$ & $-0.8$ & $-2.1$ & $+4.1$ \\*
12 (0.75) & 0.40 & 4.9 & $-4.8$ & $-0.4$ & $-2.4$ & $-4.4$ & $+5.2$ \\*
13 (0.81)$^{*}$ & 1.25 & 0.4 & $-9.3$ & $-1.4$ & $-1.2$ & $+2.1$ & $+9.8$ \\*
14 (0.88) & 0.90 & 1.6 & $-8.1$ & $-0.9$ & $+0.1$ & $-5.9$ & $+8.5$ \\*
16 (1.00) & 1.25 & 1.8 & $-7.9$ & $+0.6$ & $+2.3$ & $-8.1$ & $+8.4$ \\
\midrule
\multicolumn{8}{l}{\textit{BLOOMZ-1.1B} (baseline fallback 9.4\%)} \\*
6 (0.25) & 0.30 & 5.5 & $-3.8$ & $-2.6$ & $+0.2$ & $+0.7$ & $+4.5$ \\*
9 (0.38) & 0.20 & 6.1 & $-3.3$ & $-1.4$ & $+0.4$ & $+1.3$ & $+3.8$ \\*
13 (0.54) & 0.20 & 4.5 & $-4.9$ & $+0.3$ & $+1.1$ & $+0.7$ & $+5.6$ \\*
15 (0.62) & 0.30 & 4.0 & $-5.4$ & $+1.3$ & $+1.4$ & $+0.9$ & $+5.7$ \\*
17 (0.71) & 0.45 & 1.4 & $-8.0$ & $+0.7$ & $-1.6$ & $+0.4$ & $+9.2$ \\*
20 (0.83)$^{*}$ & 0.90 & 0.0 & $-9.3$ & $+2.6$ & $-0.6$ & $+0.2$ & $+10.6$ \\*
21 (0.88) & 0.90 & 0.0 & $-9.3$ & $+1.0$ & $+2.2$ & $-2.5$ & $+10.6$ \\*
22 (0.92) & 1.25 & 0.1 & $-9.3$ & $+4.2$ & $+3.1$ & $-1.3$ & $+10.5$ \\*
24 (1.00) & 0.40 & 5.9 & $-3.5$ & $+3.6$ & $+0.4$ & $-2.2$ & $+4.7$ \\
\midrule
\multicolumn{8}{l}{\textit{Qwen3-1.7B} (baseline fallback 22.6\%)} \\*
7 (0.25) & 0.05 & 23.0 & $+0.4$ & $+0.1$ & $+0.1$ & $+0.4$ & $0.0$ \\*
11 (0.39) & 0.10 & 21.2 & $-1.4$ & $+2.3$ & $+2.1$ & $-0.1$ & $+3.9$ \\*
15 (0.54) & 0.20 & 19.8 & $-2.8$ & $+3.7$ & $+2.9$ & $-1.2$ & $+7.9$ \\*
17 (0.61) & 0.10 & 20.6 & $-2.0$ & $+2.5$ & $+1.4$ & $-1.1$ & $+5.1$ \\*
20 (0.71) & 0.30 & 13.6 & $-9.0$ & $+5.0$ & $+3.8$ & $-4.6$ & $+19.5$ \\*
22 (0.79) & 0.90 & 9.0 & $-13.6$ & $+3.0$ & $-1.7$ & $-0.6$ & $+24.7$ \\*
24 (0.86)$^{*}$ & 1.25 & 1.9 & $-20.7$ & $+3.9$ & $-1.4$ & $-5.1$ & $+31.9$ \\*
25 (0.89) & 1.25 & 3.1 & $-19.5$ & $+4.0$ & $-0.8$ & $-3.2$ & $+30.1$ \\*
28 (1.00) & 1.25 & 7.9 & $-14.7$ & $+6.5$ & $+6.4$ & $+2.7$ & $+24.0$ \\
\midrule
\multicolumn{8}{l}{\textit{Tiny-Aya-Global-3.35B} (baseline fallback 27.8\%)} \\*
10 (0.28) & 0.45 & 23.5 & $-4.3$ & $+5.3$ & $+5.1$ & $-0.7$ & $+4.6$ \\*
14 (0.39) & 0.60 & 19.1 & $-8.7$ & $+6.9$ & $+4.5$ & $+4.2$ & $+8.9$ \\*
20 (0.56) & 0.30 & 23.9 & $-4.0$ & $+2.1$ & $+2.6$ & $+2.1$ & $+4.3$ \\*
22 (0.61) & 0.45 & 12.8 & $-15.1$ & $+9.2$ & $+4.5$ & $+4.0$ & $+15.3$ \\*
25 (0.69) & 0.20 & 19.6 & $-8.3$ & $+4.8$ & $+1.6$ & $-1.0$ & $+8.6$ \\*
28 (0.78) & 0.20 & 18.5 & $-9.3$ & $+3.6$ & $+1.9$ & $-1.0$ & $+9.6$ \\*
31 (0.86)$^{*}$ & 1.25 & 3.6 & $-24.2$ & $+14.2$ & $+7.4$ & $-1.9$ & $+24.6$ \\*
32 (0.89) & 1.25 & 1.8 & $-26.0$ & $+20.1$ & $+9.4$ & $-1.9$ & $+26.4$ \\*
36 (1.00) & 1.25 & 10.3 & $-17.5$ & $+10.4$ & $+4.8$ & $-0.7$ & $+17.8$ \\
\end{longtable}
\endgroup

%% file: tables/sae_remove_english.tex
\begin{table}[htbp]
\centering
\small
\setlength{\tabcolsep}{5pt}
\begin{tabular}{lccccc}
\toprule
 & \multicolumn{3}{c}{Fallback (\%)} & $\Delta$ PC (pp) & $\Delta$ TA (pp) \\
\cmidrule(lr){2-4}
Model & Baseline & Ablated & $\Delta$ (pp) & & \\
\midrule
\multicolumn{6}{l}{\textit{Shared preferences}} \\
Llama-3.2-1B & 22.6 & 17.3 & $-5.2$ {\scriptsize$[-6.7,-3.9]$}    & $+0.1$ {\scriptsize$[-0.1,0.2]$} & $+4.8$ \\
BLOOMZ-1.1B   & 62.8 & 45.5 & $-17.3$ {\scriptsize$[-22.0,-13.0]$} & $-0.4$ {\scriptsize$[-1.2,0.4]$} & $+16.0$ \\
Qwen3-1.7B   & 58.2 & 34.9 & $-23.2$ {\scriptsize$[-26.2,-20.1]$} & $-4.4$ {\scriptsize$[-6.5,-2.2]$} & $+18.0$ \\
\midrule
\multicolumn{6}{l}{\textit{Conflicting preferences}} \\
Llama-3.2-1B & 9.1  & 7.6  & $-1.5$ {\scriptsize$[-1.9,-1.1]$}    & $+0.6$ {\scriptsize$[0.4,0.9]$}  & $+1.0$ \\
BLOOMZ-1.1B   & 9.5  & 8.5  & $-1.0$ {\scriptsize$[-1.3,-0.7]$}    & $+0.7$ {\scriptsize$[0.4,1.0]$}  & $+0.8$ \\
Qwen3-1.7B   & 24.7 & 20.3 & $-4.4$ {\scriptsize$[-5.4,-3.4]$}    & $+4.1$ {\scriptsize$[3.0,5.3]$}  & $+4.2$ \\
\bottomrule
\end{tabular}
\caption{
\textbf{Effect of ablating English-associated SAE features on English fallback.}
We remove the decoded contribution of English-associated features at the final prompt token across the final five layers and evaluate the 100:1 DPO checkpoints on 7,176 minority-language prompts. Baseline and Ablated report English fallback before and after the intervention, and $\Delta$ denotes intervention minus baseline in percentage points. Brackets give 95\% family-bootstrap intervals. Preference correctness (PC) measures whether the response matches the condition-specific preferred meaning regardless of output language;
Target-aligned (TA) additionally requires the response to be in the target language. Ranking only target-language and English Yes/No slightly changes the baselines in Table~\ref{tab:own-amplification}.
}
\label{tab:english-ablation}
\end{table}